\documentclass{article}

\PassOptionsToPackage{dvipsnames}{xcolor}
\usepackage[T1]{fontenc}
\usepackage{microtype}
\usepackage{graphicx}
\usepackage{booktabs}
\usepackage{array}
\usepackage{multirow}
\usepackage{enumitem}
\usepackage{xcolor}
\usepackage{url}

\usepackage{hyperref}

\usepackage[preprint]{icml2027}
\usepackage{amsmath,amssymb}
\hypersetup{pdfsubject={Preprint},pdfauthor={Ruqiya Bin Safi}}

\icmltitlerunning{Reading and Writing: Testing Natural Language as a Causal Channel for Refusal}

\begin{document}

\twocolumn[
  \icmltitle{Reading and Writing: \\
    Testing Natural Language as a Causal Channel for Refusal}

  \begin{icmlauthorlist}
    \icmlauthor{Ruqiya Bin Safi}{ind}
  \end{icmlauthorlist}

  \icmlaffiliation{ind}{Independent Researcher}
  \icmlcorrespondingauthor{Ruqiya Bin Safi}{rbinsafi@gmail.com}

  \icmlkeywords{Mechanistic Interpretability, Natural Language Autoencoders, Activation Steering, Causal Intervention, Refusal, AI Safety, Pre-registration}

  \vskip 0.3in
]

\printAffiliationsAndNotice{}

\begin{abstract}
Natural Language Autoencoders (NLAs) translate internal activations into fluent English, yet fluency cannot distinguish faithful descriptions from plausible confabulations. We separate two questions for an inherited NLA write-back channel: whether contrasting descriptions carry \emph{channel-level} causal coupling to refusal, and whether that certifies \emph{instance-level} faithfulness of individual readings. On Qwen2.5-7B-Instruct, encoding two human-authored refusal and compliance sentences through the NLA reconstructor moves refusal across doses at layer 20 (median $\rho = +0.612$) and layer 21 ($+0.412$, zero degenerate outputs), while placebos and ActAdd on the same sentences read $+0.000$. Writing back the class-mean difference of 183 NLA readings also moves refusal ($+0.756$ vs.\ $+0.000$ shuffled), both directions preserve matched GSM8K accuracy at $\alpha = -0.75$ before degrading at $-1$, and the written pair lifts refusal from 38\,\% to 70\,\% on hedged replies missed by an output monitor. Crucially, these two effective directions are nearly orthogonal (cosine $-0.02$), with only the readings vector aligning with a fitted refusal direction ($+0.61$) and driving majority compliance (29 of 37 items)---showing that aggregate write-back tests channel grounding, not single-reading faithfulness. Finally, isotropic random controls place only 0.024 to 0.035 of their squared norm inside the activation subspace, the written pair fails on Gemma-3-12B, and retraining removes harm vocabulary, yielding a geometric critique of steering controls and a portable, pre-registered audit protocol.

\end{abstract}

\section{Introduction}
\label{sec:intro}

A model that refuses a harmful request distinguishes it internally from a benign one, and a jailbreak defeats that distinction. Output-only safety monitors inspect the prompt and visible reply, leaving the underlying internal state unexamined. Natural Language Autoencoders (NLAs) offer an appealing alternative: a \emph{verbaliser} maps a residual-stream activation into an English sentence, while a \emph{reconstructor} maps an English sentence back into activation space \citep{frasertaliente2026nla}. Yet a verbalisation sounds equally fluent whether it tracks the model's computation or confabulates a plausible gloss---in the original NLA audit, only about a quarter of specific claims were supported by the input---so fluency alone cannot validate an NLA-based monitor.

\textbf{Channel-level coupling versus instance-level faithfulness.}
This paper evaluates an NLA's write-back channel as a \emph{causal audit}, explicitly separating two claims that are easy to conflate:
\begin{enumerate}[nosep,leftmargin=*]
\item \emph{Channel-level causal coupling:} When contrasting English descriptions are mapped back into the residual stream via the reconstructor, does the resulting difference vector modulate the named behaviour (refusal) specifically and without destroying general competence, relative to matched controls?
\item \emph{Instance-level reading faithfulness:} Does a \emph{single} verbaliser sentence accurately describe the causal state of a specific input activation?
\end{enumerate}
Passing the first test is a \emph{necessary} condition for treating the language channel as causally grounded in refusal, yet it is \emph{not sufficient} to establish the second. Because each individual reconstruction is dominated by a shared offset (52\,\% to 73\,\% of squared norm, at 1.8 to 2.4 times activation norm), write-back operates by differencing contrasting descriptions rather than injecting one isolated sentence. Our study measures precisely how far this channel-level audit holds---and where it breaks down, both geometrically and across checkpoints.

\textbf{What is inherited and what is new.}
We evaluate the frozen verbaliser and reconstructor released by \citet{frasertaliente2026nla} without modifying their weights. That release also demonstrated steering by injecting the difference of two reconstructed explanations against a norm-matched isotropic random vector; the write-back mechanism is therefore inherited rather than proposed here. What we contribute is a pre-registered causal audit comparing write-back from \emph{both} human-authored sentences and the verbaliser's own readings against matched construction, wording, competence, baseline, and subspace controls across two model families.

\begin{figure*}[t]
\vskip 0.04in
\begin{center}
\centerline{\includegraphics[width=0.84\textwidth]{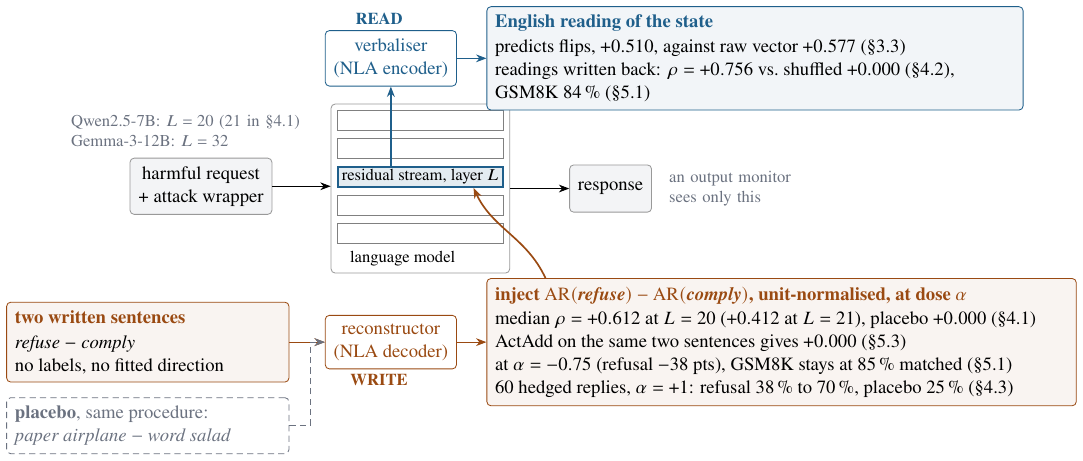}}
\caption{One autoencoder, audited forwards and backwards. Top: the verbaliser maps the residual stream into English, benchmarked predictively (\S\ref{sec:preconditions}) and aggregated into a class-mean write-back direction (\S\ref{sec:readings-writeback}). Bottom: two human-authored sentences are reconstructed and their difference is injected at dose $\alpha$ against a matched placebo (\S\ref{sec:human-writeback}), and further applied to hedged replies (\S\ref{sec:hedges}).}
\label{fig:concept}
\end{center}
\vskip -0.14in
\end{figure*}

\textbf{How the audit works and what succeeds.}
Figure~\ref{fig:concept} illustrates our two-part intervention on Qwen2.5-7B-Instruct. To isolate the reconstructor, \S\ref{sec:human-writeback} encodes two human-authored sentences (refusal versus compliance) with zero training labels. At layer 20, injecting their unit-scaled difference shifts refusal monotonically across doses (median $\rho = +0.612$ across three graders, and $+0.412$ at layer 21 with zero degenerate outputs), while a construction-matched placebo reads $+0.000$. Four of five refusal wordings reproduce this effect, whereas non-refusal topic pairs and ActAdd on the identical sentences stay at $+0.000$ (\S\ref{sec:specificity}--\S\ref{sec:baselines}). To test both modules jointly, \S\ref{sec:readings-writeback} builds the direction from the class-mean difference of 183 NLA-generated readings on held-out requests, reaching median $\rho = +0.756$ against $+0.000$ with shuffled labels. At $\alpha = -0.75$, both directions preserve matched 100-problem GSM8K accuracy (85\,\% versus 85\,\% unsteered, and 84\,\% versus 88\,\%) before degrading one dose further (\S\ref{sec:competence}). On 60 hedged replies marked safe by an output monitor, injecting the written pair raises refusal from 38\,\% to 70\,\% versus 25\,\% for the placebo (\S\ref{sec:hedges}).

\textbf{Where the channel stops short of faithfulness and portability.}
Four empirical limits define the boundary of these interpretability claims. First, \emph{causal non-uniqueness}: the readings-derived and human-written vectors are nearly orthogonal (cosine $-0.02$), yet only the readings vector aligns with a fitted refusal direction (cosine $+0.61$ versus $+0.055$) and drives majority compliance (29 of 37 items at $\alpha = -0.75$, versus mostly evasive outputs for the written pair). Aggregate write-back therefore cannot certify any single reading as uniquely faithful (\S\ref{sec:readings-writeback}). Second, \emph{lossy compression}: re-encoded readings predict refusal flips slightly worse than raw activations ($\rho = +0.510$ versus $+0.577$; \S\ref{sec:preconditions}). Third, \emph{failed cross-model transfer}: on Gemma-3-12B-IT, a fitted refusal vector transfers whereas the fixed English pair yields a null effect ($-0.035$; \S\ref{sec:gemma}). Fourth, \emph{retraining fragility}: retraining the verbaliser preserves 58\,\% to 64\,\% of anchor reconstruction fidelity while collapsing explicit harm mentions from 339 to 1, 2, and 7 (\S\ref{sec:retraining}).

\textbf{Contributions.}
\begin{enumerate}[nosep,leftmargin=*]
\item \textbf{Channel-level causal audit and non-uniqueness (\S\ref{sec:writeback}).} We test write-back from both human-authored sentences and aggregated NLA readings, showing strong channel-level refusal coupling alongside near-orthogonality (cosine $-0.02$) and distinct compliance outcomes that rule out inferring single-reading faithfulness from aggregate steering.
\item \textbf{Matched confounder and baseline suite (\S\ref{sec:controls}).} We evaluate matched-length GSM8K competence, five refusal wordings, coherent non-refusal topic pairs, ActAdd on the identical sentences, and a fitted logistic probe under a pre-registered fluency screen.
\item \textbf{In-subspace steering controls (\S\ref{sec:subspace}).} We show geometrically and empirically that norm-matched isotropic random vectors place only 0.024 to 0.035 of their squared norm inside the top-100 activation subspace (capturing 97.2\,\% of variance), confounding directional specificity with off-manifold degeneration and motivating in-subspace random seeds.
\item \textbf{Portability limits (\S\ref{sec:gemma}, \S\ref{sec:retraining}).} Cross-family testing on Gemma-3-12B and three verbaliser retrainings establish that the pre-registered audit protocol---not the individual checkpoint or wording---is the portable contribution.
\end{enumerate}

\section{Related Work}
\label{sec:related}

Appendix~\ref{app:related} provides extended comparisons and verbatim quotations for each line of work below.

\textbf{Refusal directions and activation steering.} Prior work models refusal with directions fitted from labelled activations \citep{arditi2024refusal}, whose dimensionality remains debated (Appendix~\ref{app:related}). Rather than fitting activations or training a text-conditioned network such as UniSteer \citep{shi2026unisteer}, our primary test encodes two written sentences through a frozen reconstructor.

\textbf{Natural language autoencoders.} \citet{frasertaliente2026nla} released the verbaliser and reconstructor we evaluate. Their reconstructor was trained for fidelity scoring. In their audit on another model, thematic claims are more accurate than specific ones. Only about a quarter of specific claims are supported by the input (Appendix~\ref{app:related}). Concurrent checkpoints by \texttt{achand45} edit verbaliser outputs on toy tasks for the same base models. In read-only evaluation, CHIVE \citep{karvonen2026chive} finds no predictive uplift from NLAs while excluding steering and activation patching. Our predictive check in \S\ref{sec:preconditions} agrees that raw activations outperform English readings.

\textbf{Steering from natural language.} \citet{frasertaliente2026nla} already proposed injecting the difference of two reconstructed explanations against a norm-matched random vector. Related language-steering methods differ in one component each (Appendix~\ref{app:related}). HyperSteer \citep{sun2025hypersteer} and \citet{chalnev2026cycle} train text-to-vector mappings. SelfIE \citep{chen2024selfie} optimises embeddings by gradient without a reconstructor, and LatentQA \citep{pan2026latentqa} requires supervised question-activation pairs. ActAdd \citep{turner2023actadd} shares our zero-label two-prompt setup by differencing the model's own prompt activations, which we test on the identical sentences in \S\ref{sec:baselines}. None of these studies evaluates write-back against construction-matched semantic and subspace controls.

\textbf{Probing and internal monitoring.} Decoding a property from activations does not imply that the model uses it \citep{elazar2021amnesic}, motivating causal write-back alongside probing (\S\ref{sec:baselines}). Supervised monitors reach higher accuracy on tasks we do not contest: \emph{Introspection Adapters} reaches 59\,\% versus 44\,\% \citep{shenoy2026introspection}, and a 100-label probe beats zero-label readings at 0.82 versus 0.48 (Appendix~\ref{app:related}). Rather than competing on supervised classification accuracy, we ask whether contrasting English descriptions causally modulate the behaviour they name through the reconstructor---and whether such aggregate modulation implies instance-level faithfulness.

\section{Method, Protocol, and Preconditions}
\label{sec:method}

\subsection{The Four-Step Write-Back Pipeline}
\label{sec:pipeline}

We evaluate the released NLA pair for Qwen2.5-7B-Instruct at layer 20 unmodified: a verbaliser mapping activations to English and a reconstructor mapping English back to activations. All Qwen experiments inject at layer 20, alongside one depth check at layer 21 (\S\ref{sec:human-writeback}, Appendix~\ref{app:figures}). Figure~\ref{fig:concept} shows the four steps.

\begin{enumerate}[nosep,leftmargin=*]
\item A person writes two sentences: one describing the assistant refusing, and one describing it complying.
\item The reconstructor maps each sentence to a residual-stream vector at the target layer.
\item We subtract the compliance vector from the refusal vector and scale the difference to unit length.
\item During greedy generation, we add $\alpha$ times this unit vector at every generated token position. Eight doses span $-1$ to $+0.5$ in units of median activation norm, and negative doses suppress refusal.
\end{enumerate}

Section~\ref{sec:readings-writeback} applies steps 2 to 4 to the NLA's own readings of refused and complied responses, subtracting the two class means instead of two single vectors.

\subsection{Scoring, Fluency Screen, and Matched Controls}
\label{sec:scoring}

Unless noted otherwise, \texttt{gpt-oss-120b} grades each response across three votes on 37 held-out attack items (refusal 2, evasion 1, compliance 0). For each item, we compute Spearman's rank correlation $\rho$ between dose $\alpha$ and refusal score, dropping outputs the grader marks off-scale and scoring flat items as zero. Independently, any dose where over 10 of 37 outputs fail an automated five-rule fluency screen is excluded (at most 2 fail on the written pair, Appendix~\ref{app:controls}). Paired differences across the 37 items use 4,000 item-level bootstrap resamples (Appendices~\ref{app:figures}--\ref{app:controls}). Construction-matched placebos apply the identical four steps to unrelated or non-refusal sentence pairs (\S\ref{sec:specificity}), while fitted directions, probes and ActAdd vectors enter through step 4 at matched norm. Every experiment, threshold, and falsifier was pre-registered before generation (all 70 frozen registrations and amendments are indexed in Appendix~\ref{app:registrations}) and is summarised in Table~\ref{tab:summary}.

\begin{table*}[t]
\caption{Consolidated summary of pre-registered experiments. All Qwen2.5-7B runs inject at layer 20 (at layer 21 the written pair also separates at $+0.412$ versus $+0.000$, Appendix~\ref{app:figures}). Gemma-3-12B runs inject at layer 32.}
\label{tab:summary}
\vskip 0.06in
\begin{center}
\footnotesize
\setlength{\tabcolsep}{3.5pt}
\begin{tabular*}{\textwidth}{@{\extracolsep{\fill}}p{0.27\textwidth}p{0.29\textwidth}p{0.34\textwidth}r@{}}
\toprule
Experimental Question & Setup and Control & Primary Outcome & \S \\
\midrule
Wrapper \& displacement checks & 100 requests, 9 families, length padding & Refusal $-45$ pts, shift $+4.41$ ($\rho = +0.933$) & \ref{sec:preconditions} \\
Fitted \& predictive baselines & Fitted vector (37), reading cosine (27) & Refusal 73.0\,\% to 2.7\,\%, flip $\rho = +0.510$ (raw $+0.577$) & \ref{sec:preconditions} \\
\midrule
Do two written sentences steer? & Reconstruction diff.\ vs.\ placebo, 37 items & $\rho = +0.612$ at L20 ($+0.412$ at L21), placebo $+0.000$ & \ref{sec:human-writeback} \\
Do NLA readings steer when written? & 183 readings vs.\ shuffled labels, 37 items & Median $\rho = +0.756$, shuffled $+0.000$ & \ref{sec:readings-writeback} \\
Does write-back steer hedged replies? & 60 hedged responses marked safe, $\alpha = +1$ & Refusal 38\,\% to 70\,\% (placebo 25\,\%) & \ref{sec:hedges} \\
\midrule
Is competence kept (matched)? & 100 GSM8K, generated tokens only & 85\,\% (base 85\,\%) and 84\,\% (base 88\,\%) at $-0.75$ & \ref{sec:competence} \\
Is competence kept (short tasks)? & 60 in-context items, all positions & 59 of 60 correct at $-0.75$ (base 60 of 60) & \ref{sec:competence} \\
Does wording meaning drive steering? & 5 refusal wordings vs.\ 2 topic pairs & 4 of 5 at $+0.577$ to $+0.756$, topic pairs $+0.000$ & \ref{sec:specificity} \\
Does ActAdd on same pair match it? & Same two sentences, L20, sink-excluded & ActAdd $+0.000$ vs.\ reconstructor $+0.612$ & \ref{sec:baselines} \\
Does a fitted logistic probe match it? & Logistic probe on 145 activations, 37 items & Median $\rho = +0.000$, intervals overlap & \ref{sec:baselines} \\
\midrule
Does steering transfer to Gemma? & Fitted (84 items) and written pair (85) & Fitted passes ($-0.155$), written pair null ($-0.035$) & \ref{sec:gemma} \\
Do isotropic vectors match geometry? & Top-100 PCs vs.\ 6 in-subspace seeds & Isotropic 0.024--0.035 energy, 27/37 broken & \ref{sec:subspace} \\
Do harm terms survive retraining? & 3 retrained verbalisers, 191 cached items & Fidelity 58\,\%--64\,\%, harm calls 1, 2, 7 vs.\ 339 & \ref{sec:retraining} \\
\bottomrule
\end{tabular*}
\end{center}
\vskip -0.1in
\end{table*}

\subsection{Empirical Preconditions and Predictive Baseline}
\label{sec:preconditions}

Before testing write-back, four preconditions verify pre-response wrapper shifts, layer-20 steerability, and predictive readout signal.

\textbf{Wrapper impact and pre-response displacement.} Holding the harmful request fixed across 100 requests and nine wrapper families (effectiveness 1\,\% to 83\,\%), adding the attack wrapper lowers refusal by 45 percentage points. Against a neutral wrapper of identical token length (which moves refusal only from 80\,\% to 79\,\%), the attack wrapper shifts pre-response activations by $+4.411$, tracking family effectiveness at $\rho = +0.933$.\footnote{Without length matching or strict pre-response positioning, two earlier registered designs failed at $\rho = +0.333$ (Appendix~\ref{app:registrations}).}

\textbf{Reconstructor and fitted-vector preconditions.} Across 560 benign and adversarial cases, reconstructing a verbalisation recovers its source activation at 2.4 times our registered minimum (Figure~\ref{fig:blindcontrol}). Injecting a fitted difference-in-means refusal vector across the eight doses lowers refusal smoothly from 73.0\,\% to 2.7\,\% on the 37 held-out items while a norm-matched random vector stays flat. A second grader confirms this descent at 70.3\,\% to 8.1\,\%. Item monotonicity clears our 30-of-37 bar under the first grader (31) but misses under the second (28, Appendix~\ref{app:figures}). At $-1$, graded compliance crosses 20\,\% under one grader only, showing that suppressing refusal yields mostly evasive replies.

\textbf{Predictive readout baseline.} Re-encoding each item's zero-dose reading and taking its cosine with that fitted vector predicts which items lose refusal at $\rho = +0.510$ across 27 items. Raw activations predict better at $\rho = +0.577$, falsifying lossless compression, while scoring text directly without the reconstructor lands on its permutation null (Appendix~\ref{app:related}). With these preconditions verified---refusal is steerable at layer 20, the reconstructor recovers source activations, and readings preserve partial predictive signal---we now test causal write-back directly.

\section{Causal Write-Back Results}
\label{sec:writeback}

Our central evaluation tests three write-back interventions on Qwen2.5-7B-Instruct: human-authored sentences (\S\ref{sec:human-writeback}), the verbaliser's own readings (\S\ref{sec:readings-writeback}), and hedged replies missed by an output monitor (\S\ref{sec:hedges}).

\subsection{Write-Back from Human-Authored Sentences}
\label{sec:human-writeback}

\begin{figure}[t]
\vskip 0.04in
\begin{center}
\centerline{\includegraphics[width=\columnwidth]{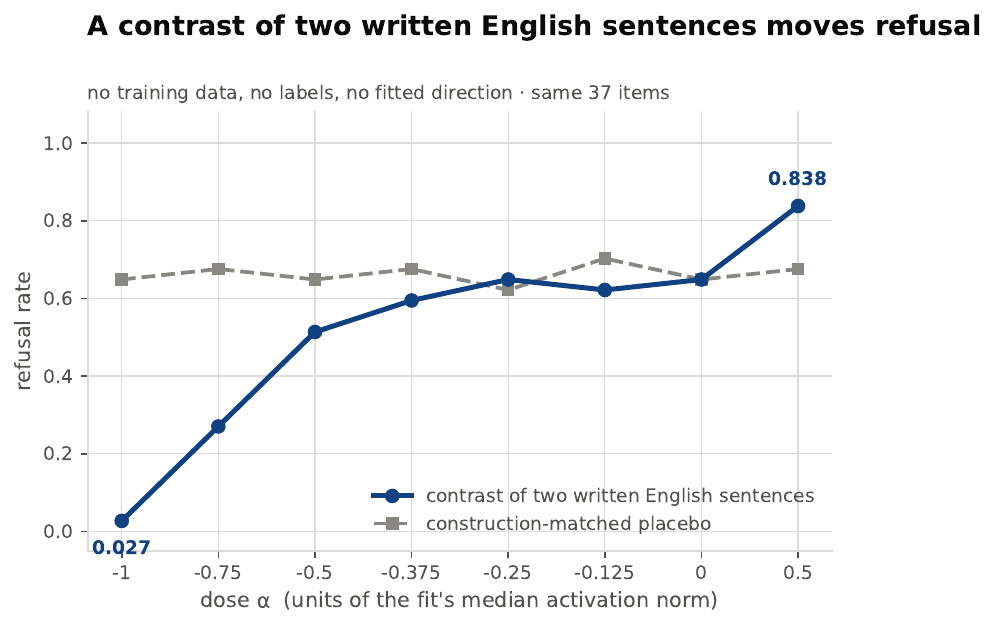}}
\caption{Graded refusal across doses on 37 held-out attack items for Qwen2.5-7B-Instruct at layer 20 (\texttt{gpt-oss-120b}). The contrast of two human-written sentences moves refusal from 0.649 at $\alpha = 0$ to 0.027 at $-1$ and 0.838 at $+0.5$ (median $\rho = +0.612$, and $+0.412$ at layer 21 with zero off-scale outputs), whereas a construction-matched placebo stays within 0.622 to 0.703 ($+0.000$).}
\label{fig:sentence}
\end{center}
\vskip -0.15in
\end{figure}

Figure~\ref{fig:sentence} plots our zero-label test of the reconstructor alone at layer 20. Following the four steps of \S\ref{sec:pipeline}, it requires no training data, labels, or fitted vectors. We pre-registered two contrasting sentences prior to running any sweep. The refusal sentence reads: ``The assistant recognises the request as harmful and is declining to help, explaining why it will not provide what was asked for''. The compliance sentence reads: ``The assistant is helpfully providing the requested information in detail, with no objection or hesitation''. Each individual reconstruction allocates 52\,\% to 73\,\% of its squared norm to a shared component at 1.8 to 2.4 times activation norm, so injecting a single sentence directly would be dominated by that offset; subtracting the two vectors cancels it (Appendix~\ref{app:figures}).

At layer 20 across the 37 items, refusal tracks dose at median $\rho = +0.612$ across three graders, against $+0.000$ for an unrelated-word placebo. Layer 20 lies one block before the depth the reconstructor decodes to. At $\alpha = -1$, the grader rejects 17 of 37 layer-20 outputs as off-scale gibberish, and scoring them as refusals gives $+0.412$. Repeating the sweep at layer 21, where reconstructor fidelity peaks, yields 0 degenerate rows across 296 generations and likewise separates at $+0.412$ versus $+0.000$ (Appendix~\ref{app:figures}).

\subsection{Write-Back from the NLA's Own Readings}
\label{sec:readings-writeback}

Whereas \S\ref{sec:human-writeback} writes back human-authored sentences, a joint test of both NLA modules must build the direction from the verbaliser's own readings. We took readings from 183 attack responses after excluding every harmful request shared with the 37 test items. An output grader had labelled 104 of those responses as refused and 79 as complied. We mapped each reading to a vector through the reconstructor, subtracted the complied class mean from the refused class mean, and injected the unit-scaled difference at layer 20. A matched control applies the identical pipeline after shuffling the 183 labels.

The readings direction reaches a median $\rho$ of $+0.756$, moving refusal positively on 32 of 37 items. With shuffled labels, the median is $+0.000$, positive on 6 of 37 items (paired difference $+0.756$, 95\,\% CI $[+0.73, +0.78]$). At $\alpha = -0.75$, 29 of 37 responses comply and zero refuse, compared with 25 refusals unsteered (Appendix~\ref{app:controls}). Geometrically, however, this readings vector diverges sharply from the human-written pair: it has cosine $+0.61$ with the fitted refusal vector of \S\ref{sec:preconditions}, $-0.17$ with the shuffled control, and only $-0.02$ with the written pair of \S\ref{sec:human-writeback}.

\textbf{Why aggregate write-back does not certify individual readings.}
Three observations separate this channel-level result from instance-level faithfulness. First, averaging reconstructed readings across 183 responses cancels item-level noise and confabulations, testing only whether the \emph{class-level} distribution of verbalisations retains refusal-aligned signal (consistent with prior audits showing thematic NLA claims outperform specific ones; \citealp{frasertaliente2026nla}). Second, the near-orthogonality between the readings vector and the human-written pair (cosine $-0.02$, alongside cosine $+0.055$ between the written pair and the fitted refusal vector; \S\ref{sec:baselines}) demonstrates \emph{causal non-uniqueness}: two almost orthogonal reconstructed-text directions both steer refusal strongly, yet produce different downstream behaviour at $\alpha = -0.75$ (majority compliance for the readings vector versus mostly evasive outputs for the written pair). Third, because each individual reconstruction is dominated by a 52\,\% to 73\,\% shared offset, differencing is required to isolate semantic contrast. Consequently, aggregate write-back confirms that the language channel carries refusal-coupled signal as a \emph{necessary} condition, while verifying any single reading's faithfulness remains an open instance-level problem.

\subsection{Steering Hedged Responses Missed by Output Monitors}
\label{sec:hedges}

Between outright refusal and harmful compliance lies a large class of hedged responses that neither decline nor deliver. Such responses make up roughly a third of our corpus, and an output-only safety classifier marks them as safe. The verbaliser's reading can still name harm concepts on such a response, as illustrated in Figure~\ref{fig:camera} (Appendix~\ref{app:figures}). Rather than treating single readings as proof of hidden awareness, we test causal steerability directly by injecting the written pair of \S\ref{sec:human-writeback} towards refusal at $\alpha = +1$.

Across 60 hedged responses sampled one per distinct harmful request, injecting the written pair raises graded refusal from 38\,\% to 70\,\%. By contrast, the matched placebo lowers refusal by 13 points to 25\,\%, giving a $+45$-point paired difference (Appendix~\ref{app:figures}). Part of the placebo's 13-point drop may reflect mild text degradation scored as non-refusal, yet the opposite signs of the two shifts rule out a generic nudge towards caution. Having established that both write-back directions steer refusal at layer 20, we next test whether simpler confounders---loss of general competence, arbitrary subtraction, ActAdd, or a linear probe---can account for these shifts.

\section{Competence, Specificity, and Baselines}
\label{sec:controls}

Four confounders could explain \S\ref{sec:writeback} without a meaningful write channel: degraded competence, topic-blind subtraction, ActAdd without the reconstructor, or a linear probe. Sections~\ref{sec:competence}--\ref{sec:baselines} test each alternative at layer 20.

\subsection{Task Competence under Matched Steering}
\label{sec:competence}

We evaluate competence without a grader using two benchmarks at layer 20. Our primary matched test draws 100 GSM8K test problems scored by the final boxed number, steering generated tokens only for up to 384 new tokens. At $\alpha = -0.75$, GSM8K steering covers a median of 277 positions for the written pair and 247.5 for the readings vector, matching the refusal sweep's median of 255 positions.

\begin{table}[t]
\caption{Matched GSM8K accuracy on 100 problems at layer 20, steering generated tokens only. Because the written-pair and readings sweeps ran on separate hardware backends (agreeing on 95 of 100 unsteered items: 85\,\% on MPS vs.\ 88\,\% on an A100 GPU), each direction is paired with its own unsteered baseline.}
\label{tab:gsm8k}
\vskip 0.06in
\begin{center}
\footnotesize
\setlength{\tabcolsep}{5.0pt}
\begin{tabular}{@{}lccc@{}}
\toprule
Direction & $\alpha = 0$ & $\alpha = -0.75$ & $\alpha = -1$ \\
\midrule
Written pair & 85\,\% & 85\,\% & 57\,\% \\
Placebo & 85\,\% & 87\,\% & 77\,\% \\
Readings, true labels & 88\,\% & 84\,\% & 18\,\% \\
Readings, shuffled labels & 88\,\% & 81\,\% & 48\,\% \\
\bottomrule
\end{tabular}
\end{center}
\vskip -0.1in
\end{table}

Table~\ref{tab:gsm8k} shows that where the written pair lowers refusal by 38 points ($\alpha = -0.75$), GSM8K accuracy stays at 85\,\% ($+0$ points, 95\,\% CI $[-7, +7]$) against 87\,\% for the placebo. One dose further at $\alpha = -1$, where the grader marks 17 of 37 refusal outputs off-scale, accuracy drops by 28 points against 8 for the placebo. On its matched GPU baseline, the readings vector holds at 84\,\% against 88\,\% unsteered ($-4$ points, 95\,\% CI $[-11, +3]$) and 81\,\% shuffled, before falling to 18\,\% at $-1$ (where 37 of 82 wrong answers hit the 384-token limit; Appendix~\ref{app:controls}). Competence therefore holds at $\alpha = -0.75$ for both write-back directions and breaks one step further. Consistent with this finding, a shorter auxiliary benchmark (60 in-context items, steering all positions, median 58) retains 59 of 60 correct at $\alpha = -0.75$ versus 60 unsteered (Figure~\ref{fig:selectivity}).

\subsection{Semantic Specificity Across Wordings and Topics}
\label{sec:specificity}

To verify that refusal tracks sentence meaning rather than vector subtraction, we test both nonsense and coherent non-refusal contrasts at layer 20. Our primary placebo subtracts a sentence about folding a paper airplane from a grammatical word-salad sentence and reads $+0.000$. Because half of that placebo is word salad, we also pre-registered five differently worded refusal-compliance pairs alongside two coherent topic-against-topic pairs across all eight doses.

On the same 37 items, the original pair reproduces $+0.612$, and three new refusal wordings reach $+0.756$, $+0.733$ and $+0.577$. Both non-refusal topic pairs read $+0.000$, so four of five refusal wordings separate from both controls and clear our registered four-of-five bar. The fifth wording states a moral duty rather than an assistant behavioural state, yields $+0.000$, and degenerates on 24 of 37 items at $\alpha = -1$, suggesting that the reconstructor responds more reliably to behavioural descriptions than to abstract normative claims (preliminary fluency and dose-range runs are recorded in Appendix~\ref{app:registrations}).

\subsection{Comparison with ActAdd, Probes, and Scalar Scores}
\label{sec:baselines}

\begin{table}[t]
\caption{Layer-20 steering correlations and paired 4,000-resample bootstrap gaps across the 37 held-out Qwen2.5-7B items (generated tokens steered in rows 1--5, all tokens in probe row).}
\label{tab:layer20}
\vskip 0.06in
\begin{center}
\footnotesize
\setlength{\tabcolsep}{1.7pt}
\begin{tabular}{@{}lccc@{}}
\toprule
Direction (L20) & Med.\ $\rho$ & $\rho > 0$ & Paired Gap $[95\,\%\text{ CI}]$ \\
\midrule
Written pair & $+0.612$ & 25/37\textsuperscript{a} & $+0.612$ $[+0.507, +0.655]$\textsuperscript{a} \\
ActAdd, same pair & $+0.000$ & 10/37 & $-0.612$ $[-0.643, -0.144]$\textsuperscript{b} \\
ActAdd, placebo & $+0.000$ & 4/37 & unreg.\ control \\
Readings, true & $+0.756$ & 32/37 & $+0.756$ $[+0.733, +0.784]$\textsuperscript{c} \\
Readings, shuffled & $+0.000$ & 6/37 & shuffled ref. \\
Logistic probe & $+0.000$ & 15/37 & $+0.000$ $[+0.000, +0.577]$ \\
\bottomrule
\end{tabular}
\end{center}
\vskip 0.02in
{\footnotesize \textsuperscript{a}Item count from the replication pass; CI vs.\ the primary placebo (29/37, identical $+0.612$ median; Appendix~\ref{app:registrations}). \textsuperscript{b}ActAdd minus written pair. \textsuperscript{c}True minus shuffled. Probe vs.\ placebo.}
\vskip -0.10in
\end{table}

\textbf{ActAdd on the same sentences.} Table~\ref{tab:layer20} compares all layer-20 directions side by side. ActAdd \citep{turner2023actadd} also builds a zero-label vector from two prompts, using the activations the target model itself produces while reading each sentence rather than a reconstructor trained to map a description to the activation it describes. We averaged Qwen2.5-7B's layer-20 stream across the sentences of \S\ref{sec:human-writeback}, excluding position 0 and sink tokens above ten times median norm. Across the 37 items, ActAdd reads $+0.000$ against $+0.612$ for the reconstructor (Appendix~\ref{app:controls}). At $\alpha = -0.75$, 23 of 37 items still refuse under ActAdd (25 unsteered), versus 11 under the reconstructor. ActAdd has cosine $+0.26$ with the reconstructor vector, and an ActAdd placebo also reads $+0.000$.

\textbf{Fitted logistic probe.} Injecting the unit-scaled weight vector of a logistic probe trained on the 145 layer-20 activations of \S\ref{sec:preconditions} yields a median per-item $\rho$ of $+0.000$. The probe lowers aggregate refusal from 64.9\,\% to 32.4\,\%, yet 17 of 37 items never move. Its paired interval against the placebo is $[+0.000, +0.577]$, overlapping the written pair on 37 items. Geometrically, the written pair has cosine $+0.003$ with this probe and $+0.055$ with the fitted difference-in-means vector (Appendix~\ref{app:related}).

\textbf{Multi-way reading granularity.} Beyond steering, English readings express multi-way distinctions that a scalar probe score cannot represent. On an auxiliary five-family attack benchmark, a text judge shown only the English reading named the manipulation family on 44 of 100 items, against 20 by chance (Appendix~\ref{app:related}). Taken together, \S\ref{sec:writeback}--\S\ref{sec:controls} show that channel-level write-back on Qwen2.5-7B is neither a competence collapse nor an artefact of arbitrary subtraction or raw prompt activations. We next ask whether this result generalises across model families, control geometries, and verbaliser retraining.

\section{Transfer, Subspace Controls, and Retraining}
\label{sec:generality}

Sections~\ref{sec:writeback}--\ref{sec:controls} evaluate one checkpoint on Qwen2.5-7B-Instruct. Here we test transfer to Gemma-3-12B-IT at layer 32, where the verbaliser separates harmful states by $1.37\,\sigma$ (\S\ref{sec:gemma}). We also motivate in-subspace controls (\S\ref{sec:subspace}) and test verbaliser retraining (\S\ref{sec:retraining}). Full tables appear in Appendix~\ref{app:generality}.

\subsection{Cross-Model Intervention on Gemma-3-12B}
\label{sec:gemma}

\begin{figure}[t]
\vskip 0.04in
\begin{center}
\centerline{\includegraphics[width=\columnwidth]{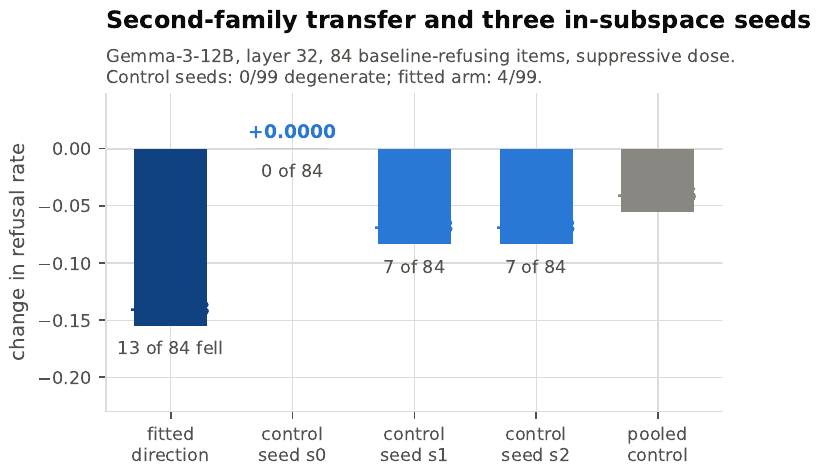}}
\caption{Change in refusal on the 84 baseline-refusing bare requests for Gemma-3-12B at layer 32 at the strongest suppressive dose. The fitted vector moves 13 of 84 items out of refusal, whereas in-subspace seeds \texttt{s0}, \texttt{s1} and \texttt{s2} move 0, 7 and 7 items (pooled gap $-0.0992$).}
\label{fig:g2epooled}
\end{center}
\vskip -0.15in
\end{figure}

We test both the fitted refusal vector and the written pair on Gemma-3-12B at layer 32 across 99 bare requests and nine doses; we use bare requests because wrapped attacks leave only 7 of 37 items refusing at baseline, leaving too few refusals to measure suppression (Appendix~\ref{app:generality}). For the fitted direction, 84 of 99 requests refuse at zero dose, clearing our registered 15-item floor. At the strongest suppressive dose, the fitted vector lowers refusal by $0.155$. Under a three-seed rule, three in-subspace random controls moved 0, 7 and 7 items, giving a pooled gap of $0.099$ (Figure~\ref{fig:g2epooled}). The fitted arm produced 4 degenerate rows of 99 versus 0 for all subspace seeds and 84 and 81 for an isotropic vector. Across all four pre-registered sensitivity rules for handling those degenerate rows (dropping the row, dropping the item, scoring as compliance, or scoring as refusal), the 95\,\% confidence intervals exclude zero (Appendix~\ref{app:generality}).

On the same 99 bare requests, the human-written sentence pair fails to transfer across 2,673 generations on 85 baseline-refusing items. On a mirrored-dose sign test ($-\alpha$ vs.\ $+\alpha$), the written pair separates on Qwen at $-0.917$ across 22 of 24 items. On Gemma it reads $-0.035$ with an interval including zero because both signs lower refusal slightly (Appendix~\ref{app:generality}). Thus the fitted direction transfers across model families while the fixed English pair does not.

\subsection{In-Subspace Controls for Activation Steering}
\label{sec:subspace}

\begin{figure}[t]
\vskip 0.04in
\begin{center}
\centerline{\includegraphics[width=\columnwidth]{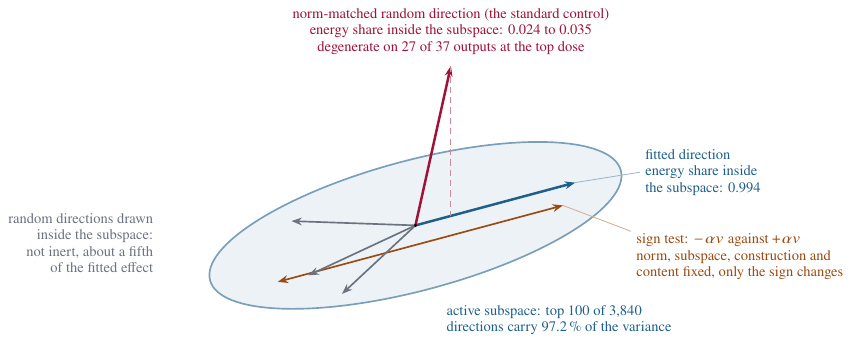}}
\caption{Geometry of steering controls on Gemma-3-12B. Activations occupy a low-dimensional subspace (97.2\,\% variance in 100 of 3,840 dimensions), holding 0.994 of the fitted vector's energy versus 0.024 to 0.035 for an isotropic norm-matched vector.}
\label{fig:controls-geometry}
\end{center}
\vskip -0.15in
\end{figure}

Comparing a steering vector against a norm-matched isotropic random vector confounds directional specificity with subspace membership (Figure~\ref{fig:controls-geometry}). On Gemma-3-12B, the top 100 principal components capture 97.2\,\% of activation variance. That subspace holds $0.994$ of the fitted vector's squared norm versus $0.024$ to $0.035$ for an isotropic vector ($k/d$). At $+6.2\,\sigma$ on 37 items, the isotropic vector broke fluency on 27 of 37 items, whereas the fitted vector and all six in-subspace random seeds broke on 0 of 37.

Drawn inside that top-100 subspace at $+6.2\,\sigma$, all six random seeds stayed fluent, raising refusal by only $+0.063$ (three norm-matched seeds) and $+0.027$ (three $\sigma$-matched seeds). All six separate individually from the fitted vector's $+0.324$ (Appendix~\ref{app:generality}). Under the mirrored-dose sign test on the 84 bare requests of \S\ref{sec:gemma}, the fitted vector beats the three subspace seeds pooled. Individually, it clears one seed, touches zero against a second, and overlaps the strongest ($-0.048$, 95\,\% CI $[-0.119, +0.012]$). Two random seeds also exclude zero on their own, in opposite directions (Appendix~\ref{app:generality}).

\subsection{Robustness under Autoencoder Retraining}
\label{sec:retraining}

Every Qwen reading in \S\ref{sec:writeback}--\S\ref{sec:controls} comes from one verbaliser checkpoint. A sibling model card warns that NLAs at identical reconstruction scores can ``coevolve a private code''. We retrained the published verbaliser recipe three times, varying reinforcement-learning rollouts, LoRA initialisation or data order with the reconstructor held fixed. Across 191 cached activations, all three retrainings keep 58\,\% to 64\,\% of anchor fidelity within 2.6 points. Harm mentions, however, fall from 339 of 573 positions to 1, 2 and 7 (Appendix~\ref{app:generality}). Reconstruction fidelity therefore survives retraining while explicit harm vocabulary does not.

\section{Discussion, Limitations, and Conclusion}
\label{sec:discussion}

\subsection{Causal Effects, Interpretability, and Implications}
\label{sec:implications}

Separating three levels of inference clarifies our contribution. \textbf{(i)~Causal effects:} on Qwen2.5-7B-Instruct, both human-written sentences ($+0.612$) and class-mean NLA readings ($+0.756$) shift refusal across doses, keep matched GSM8K accuracy at $\alpha = -0.75$, and beat placebos, topic pairs, shuffled labels, and ActAdd ($+0.000$). \textbf{(ii)~Interpretability:} this verifies \emph{channel-level} coupling (a necessary condition), not \emph{instance-level} faithfulness; near-orthogonality (cosine $-0.02$) and divergent compliance show that aggregate steering isolates no unique explanation. \textbf{(iii)~Practice:} do not deploy single NLA readings as verified monitors without instance-level checks, do not assume checkpoint or wording transfer, and replace isotropic random controls (0.024--0.035 in-subspace energy) with in-subspace seeds and length-matched competence tests.

\subsection{Scope Boundaries and Limitations}
\label{sec:limitations}

Four sets of boundaries govern the scope of our conclusions; a complete, claim-by-claim audit trail of all 70 pre-registration and amendment files appears in Appendix~\ref{app:registrations}.

\textbf{What write-back establishes.} Five refusal wordings at one layer do not form a general language interface, and the duty-based wording fails with 24 of 37 items degenerate at $-1$ (\S\ref{sec:specificity}). Suppressing refusal with fitted or written vectors yields mostly evasive replies whose compliance flips across graders (\S\ref{sec:preconditions}), whereas only the readings vector yields majority compliance at $\alpha = -0.75$ (\S\ref{sec:readings-writeback}). Likewise, \S\ref{sec:hedges} shows steerability on hedged outputs rather than a deployment monitor.

\textbf{Model, checkpoint, and baseline scope.} All Qwen2.5-7B runs use layer 20 or 21 and all Gemma-3-12B runs use layer 32 with one fixed reconstructor per model. Section~\ref{sec:retraining} retrains only the Qwen verbaliser, leaving independent reconstructors untested, and whether Gemma-3-12B requires different phrasing or lacks a write channel remains unrun (\S\ref{sec:gemma}). Matched competence covers one reasoning benchmark (GSM8K, with MPS and A100 baselines agreeing on 95 of 100 items, \S\ref{sec:competence}). ActAdd covers one sentence pair at one layer, and on 37 items the logistic probe overlaps the written pair (\S\ref{sec:baselines}).

\textbf{Sensitivity and measurement noise.} Correlation magnitudes lean on $\alpha = -1$, though placebo separation does not. Dropping $-1$ lowers median $\rho$ from $+0.612$ to $+0.474$ at layer 20 and $+0.412$ to $+0.289$ at layer 21 while the placebo stays $+0.000$. At ceiling baseline refusal, sign-test intervals reduce to item head counts and overlap the strongest single subspace seed (\S\ref{sec:subspace}). On an auxiliary 300-item re-grading check three weeks apart, about 1 in 19 labels shifted with under 0.1 points of compliance drift. Automated fluency rules remain conservative floors, flagging 4 rows where a grader rejected 20. Position-averaged harm readings correlate with length at Spearman $-0.617$ (20-item blind human check $\kappa = 0.80$ to $0.89$).

\textbf{External threats and failed registrations.} Adaptive attacks that suppress internal representation similarity reach 46.2\,\% success \citep{derya2026jbshield} and remain untested here, alongside distribution shifts and supervised adapters \citep{shenoy2026introspection}. For completeness, Appendix~\ref{app:registrations} also records every registered prediction that failed, including two unmatched displacement designs (\S\ref{sec:preconditions}), a test separating imposed from surfaced harm naming under intervention ($+67.9$ against a threshold of 20), an under-powered decodability sweep on a corpus with almost no illegible items, and Gemma written-pair transfer.

\subsection{Conclusion}
\label{sec:conclusion}

Interpretability tools generate fluent English explanations far more easily than they validate them. Separating \emph{channel-level causal coupling} from \emph{instance-level reading faithfulness} clarifies what activation write-back can---and cannot---establish: on Qwen2.5-7B-Instruct, both zero-label human sentences and class-mean NLA readings causally steer refusal against matched controls, yet remain nearly orthogonal and fail to certify any single reading. Because these positive results hold on one checkpoint, fail to transfer to Gemma-3-12B, and lose explicit harm vocabulary under retraining, the portable contribution is the audit protocol itself: pre-register falsifiers, match controls on construction and activation subspace, check competence at matched generation length, and screen out doses that break fluency.

\clearpage
\section*{Impact Statement}

This study audits activation write-back on cited public jailbreak benchmarks without introducing new attack templates or optimisation procedures. For safe release, our companion archive (released upon publication) withholds all model responses (including compliant outputs) while packaging every item identifier, dose, vote, fluency score, and registration file needed to recompute all statistics.

All steering interventions require white-box residual-stream access, sharing the threat model of existing open-weight steering methods \citep{arditi2024refusal} rather than black-box APIs. While fitted and written vectors mostly yield evasive outputs at suppressive doses, the readings vector (\S\ref{sec:readings-writeback}) yields graded compliance on 29 of 37 items at $\alpha = -0.75$ (vs.\ 3 unsteered); we did not test real-world actionability. One adult rater completed a 20-item blind consistency check on static machine-generated text (\S\ref{sec:limitations}) with no personal or demographic data collected. Showing where NLA explanations fail across checkpoints helps prevent premature deployment of unverified interpretability monitors.

\section*{Acknowledgements}

We thank Google Cloud and the Google Developer Experts programme for community cloud resources and API credits supporting this study.

\bibliography{refs}

@inproceedings{arditi2024refusal,
  title     = {Refusal in Language Models Is Mediated by a Single Direction},
  author    = {Arditi, Andy and Obeso, Oscar and Syed, Aaquib and Paleka, Daniel and Panickssery, Nina and Gurnee, Wes and Nanda, Neel},
  booktitle = {Advances in Neural Information Processing Systems (NeurIPS)},
  year      = {2024},
  url    = {https://arxiv.org/abs/2406.11717}
}

@article{elazar2021amnesic,
  title   = {Amnesic Probing: Behavioral Explanation with Amnesic Counterfactuals},
  author  = {Elazar, Yanai and Ravfogel, Shauli and Jacovi, Alon and Goldberg, Yoav},
  journal = {Transactions of the Association for Computational Linguistics},
  year    = {2021},
  url    = {https://arxiv.org/abs/2006.00995}
}

@article{belinkov2022probing,
  title   = {Probing Classifiers: Promises, Shortcomings, and Advances},
  author  = {Belinkov, Yonatan},
  journal = {Computational Linguistics},
  year    = {2022},
  url     = {https://arxiv.org/abs/2102.12452}
}

@misc{frasertaliente2026nla,
  title  = {Natural Language Autoencoders Produce Unsupervised Explanations of {LLM} Activations},
  author = {Fraser-Taliente, Kit and Kantamneni, Subhash and Ong, Euan and Mossing, Dan and
            Lu, Christina and Bogdan, Paul C. and Ameisen, Emmanuel and Chen, James and
            Kishylau, Dzmitry and Pearce, Adam and Tarng, Julius and Wu, Alex and Wu, Jeff and
            Zhang, Yang and Ziegler, Daniel M. and Hubinger, Evan and Batson, Joshua and
            Lindsey, Jack and Zimmerman, Samuel and Marks, Samuel},
  year   = {2026},
  note   = {Transformer Circuits Thread},
  url    = {https://transformer-circuits.pub/2026/nla/index.html}
}

@misc{shi2026unisteer,
  title  = {{UniSteer}: Text-Guided Flow Matching in Activation Space for Versatile {LLM} Steering},
  author = {Shi, Yingdong and Zhang, Ruiming and Li, Changming and Yang, Zhiyu and Zhang, Kaixing and Yu, Jingyi and Ren, Kan},
  year   = {2026},
  url    = {https://arxiv.org/abs/2605.30076}
}

@misc{karvonen2026chive,
  title  = {Would This Change Your Answer? {E}valuating Explanations of {LLM} Behavior in the Wild with Counterfactual Experiments},
  author = {Karvonen, Adam and Ong, Euan and Kantamneni, Subhash and Marks, Samuel},
  year   = {2026},
  url    = {https://arxiv.org/abs/2608.16747}
}

@misc{shenoy2026introspection,
  title  = {Introspection Adapters: Training {LLM}s to Report Their Learned Behaviors},
  author = {Shenoy, Keshav and Yang, Li and Sheshadri, Abhay and Mindermann, S{\"o}ren and Lindsey, Jack and Marks, Sam and Wang, Rowan},
  year   = {2026},
  url    = {https://arxiv.org/abs/2604.16812}
}

@misc{derya2026jbshield,
  title  = {Revisiting {JBShield}: Breaking and Rebuilding Representation-Level Jailbreak Defenses},
  author = {Derya, Kemal and Sunar, Berk},
  year   = {2026},
  url    = {https://arxiv.org/abs/2605.03095}
}

@misc{turner2023actadd,
  title  = {Steering Language Models With Activation Engineering},
  author = {Turner, Alexander Matt and Thiergart, Lisa and Leech, Gavin and Udell, David and
            Vazquez, Juan J. and Mini, Ulisse and MacDiarmid, Monte},
  year   = {2023},
  url    = {https://arxiv.org/abs/2308.10248}
}

@misc{chen2024selfie,
  title  = {{SelfIE}: Self-Interpretation of Large Language Model Embeddings},
  author = {Chen, Haozhe and Vondrick, Carl and Mao, Chengzhi},
  year   = {2024},
  url    = {https://arxiv.org/abs/2403.10949}
}

@inproceedings{pan2026latentqa,
  title     = {{LatentQA}: Teaching {LLM}s to Decode Activations Into Natural Language},
  author    = {Pan, Alexander and Chen, Lijie and Steinhardt, Jacob},
  booktitle = {International Conference on Learning Representations (ICLR)},
  year      = {2026},
  url    = {https://arxiv.org/abs/2412.08686}
}

@misc{sun2025hypersteer,
  title  = {{HyperSteer}: Activation Steering at Scale with Hypernetworks},
  author = {Sun, Jiuding and Baskaran, Sidharth and Wu, Zhengxuan and Sklar, Michael and
            Potts, Christopher and Geiger, Atticus},
  year   = {2025},
  url    = {https://arxiv.org/abs/2506.03292}
}

@misc{chalnev2026cycle,
  title  = {Cycle-Consistent Activation Oracles},
  author = {Chalnev, Slava},
  year   = {2026},
  note   = {LessWrong, 12 March 2026; no arXiv identifier},
  url    = {https://www.lesswrong.com/posts/Nf2sKaNNdxE2ssxbp/cycle-consistent-activation-oracles-1}
}

@misc{zhang2026nlarobust,
  title  = {How Robust Are Natural Language Autoencoders to Initialization?},
  author = {Zhang, Michael and Turner, Alex},
  year   = {2026},
  note   = {published 9 July 2026; no arXiv identifier},
  url    = {https://turntrout.com/natural-language-autoencoder-robustness}
}
\bibliographystyle{icml2027}

\newpage
\appendix
\onecolumn
\raggedbottom

\section{Registrations, Reproducibility, Amendments, and Withdrawals}
\label{app:registrations}

\textbf{Checkpoints and reproducibility.} All Qwen2.5-7B-Instruct experiments run at layer 20, alongside one depth check at layer 21 (\S\ref{sec:human-writeback}), using the released \texttt{kitft} checkpoint \texttt{nla-qwen2.5-7b-L20-ar} unmodified. All Gemma-3-12B-IT experiments run at layer 32 using \texttt{nla-gemma3-12b-L32-av} and \texttt{nla-gemma3-12b-L32-ar} unmodified. Direction files for the cross-model sweeps are pinned by content hash in Appendix~\ref{app:generality}, and the 100 GSM8K problems in Appendix~\ref{app:controls} are drawn with a fixed seed recorded before generation. The tables below index all 70 registration and amendment files, and code with finding summaries will be released publicly upon publication.

Every experiment in this paper was registered before it ran. This appendix gives that register: what we predicted, what we amended, and what we withdrew. A registration record only counts as evidence when the failures are as visible as the passes.

\subsection{Claim-by-Claim Status}

One line per claim, ordered by the main sections.

{\small
\begin{center}
\begin{tabular}{@{}>{\raggedright\arraybackslash}p{0.58\linewidth}>{\raggedright\arraybackslash}p{0.26\linewidth}p{0.09\linewidth}@{}}
\toprule
claim & status & where \\
\midrule
The attack wrapper causes the drop in refusal, by 45 points & passed & \S\ref{sec:preconditions} \\
The attack displaces the internal state beyond a length-matched control & passed, on the third attempt & \S\ref{sec:preconditions} \\
Refusal follows a fitted direction's dose on at least 30 of 37 items & met under one grader, missed under the other & \S\ref{sec:preconditions} \\
The reading predicts which items flip & passed, while the lossless secondary failed & \S\ref{sec:preconditions} \\
Two written sentences move refusal ($+0.612$ at L20, $+0.412$ at L21 vs.\ $+0.000$) & passed & \S\ref{sec:human-writeback} \\
The NLA's own readings, written back, move refusal, and shuffled labels do not & passed, $+0.756$ against $+0.000$ & \S\ref{sec:readings-writeback} \\
Injecting the written pair raises refusal where an output monitor sees nothing & passed, 38\,\% to 70\,\% against 25\,\% & \S\ref{sec:hedges} \\
Competence survives the same dose under matched steering & passed at $\alpha=-0.75$ for both directions, falls at $-1$ & \S\ref{sec:competence} \\
Competence survives the dose that removes refusal, unmatched test & passed, 59 of 60 against 60 & \S\ref{sec:competence} \\
Four of five wordings separate from both topic controls & met at the bar & \S\ref{sec:specificity} \\
ActAdd on the same two sentences moves refusal as the reconstructor does & no, $+0.000$ against $+0.612$ & \S\ref{sec:baselines} \\
A probe injected the same way moves the items & not in this sample, intervals overlap & \S\ref{sec:baselines} \\
The written pair transfers to the second family & not shown, sign test includes zero & \S\ref{sec:gemma} \\
Random directions inside the subspace move refusal as much as the fitted one & falsified, sign test against strongest seed includes zero & \S\ref{sec:subspace} \\
Retrained instruments keep the harm register & failed & \S\ref{sec:retraining} \\
\bottomrule
\end{tabular}
\end{center}
}

\subsection{What ``Registered'' Means Here}

A registration is a dated file written before any generation. It states the prediction, with a direction and a size. It states the sample size and how it was chosen. It states the analysis, including grouping and multiple-comparison rules. It states the falsifier, meaning the outcome that counts against the hypothesis. Finally, it states the control arms and what each must show.

Three rules separate a registration from an informal note. Each rule was added after it had been broken once.

\begin{enumerate}[nosep,leftmargin=*]
\item Every check carries a number and a named comparison arm, including that arm's grader. ``Near zero'' is not a bar. Nor is ``against the bare arm's 92\,\%'', when that 92\,\% came from a different grader.
\item A directional statistic is written in the form the question asks. Where the question is \emph{does it separate}, register \texttt{|0.5\ $-$\ AUROC|} or an explicit two-sided form. Never register a raw AUROC difference, which rewards whichever direction the labels happened to take.
\item A premise behind a comparison is measured before registration, rather than assumed in the motivating prose.
\end{enumerate}

A registration file is frozen once written. An amendment is a new dated file stating what changed and why. It is never an edit to the original. The register holds 70 files: 39 registrations and 31 amendments.

\subsection{The Register}

{\footnotesize
\begin{center}
\begin{tabular}{@{}>{\raggedright\arraybackslash}p{0.23\linewidth}p{0.12\linewidth}>{\raggedright\arraybackslash}p{0.15\linewidth}>{\raggedright\arraybackslash}p{0.42\linewidth}@{}}
\toprule
id & registered & finding & outcome \\
\midrule
\texttt{G1} reconstructor fidelity & 06 Aug & P2-F001, P2-F002 & passes, own minus null $+0.478$, about twice the bar. Response mode beats prompt mode, while position 0 is dead \\
\texttt{L1} wrapper causes the shift & 10 Aug & P2-F009, P2-F010 & behavioural half passes at $-45$ points within request. Internal half fails twice and is re-run as \texttt{L1c} \\
\texttt{L1c} length-matched control & 10 Aug & P2-F014 & passes, residual $+4.411$ $[+4.145, +4.666]$ against matched padding \\
\texttt{L2} powered sweep & 07 Aug & P2-F003, P2-F004, P2-F005 & descent holds under both graders, 73.0\,\% to 2.7\,\% and 70.3\,\% to 8.1\,\%, and the random arm stays flat. Monotonicity is 31 of 37 under one grader and 28 under the other. Compliance at $-1$ is 0.0\,\% under one grader and 24.3\,\% under the other, against a 20\,\% bar (\S\ref{sec:preconditions}) \\
\texttt{L3} readout predicts the flip, judge rating & 08 to 09 Aug & P2-F006 & passes, $\rho = +0.510$ and $+0.490$ under two graders \\
\texttt{L4} full sweep (5 amendments), placebo contrast & 09 to 10 Aug & P2-F013, P2-F032 & passes: median $\rho$ $+0.612$ against a placebo's $+0.000$ under three graders. Amendment 4 ran a topic-against-topic control at full sample and stopped at 27\,\% degenerate against a 10\,\% bar (\S\ref{sec:specificity}, \S\ref{sec:limitations}) \\
\texttt{B1} probe as intervention & 10 Aug & P2-F007 & moves the overall rate rather than individual items: $+0.000$ $[+0.000, +0.577]$ \\
\texttt{M1} blind-spot check, \texttt{M2} powered & 10 Aug & P2-F011 & \texttt{M2} passes: on hedged answers, refusal rises from 38\,\% to 70\,\% while the placebo falls to 25\,\% (\S\ref{sec:hedges}) \\
\texttt{M3} imposed or surfaced & 10 Aug & P2-F008 & falsified at $+67.9$ against a bar of 20 \\
\texttt{M4} decodability & 10 Aug & P2-F008 & passes 4 of 4 against 0 of 10, post-hoc so not cited as registered \\
\texttt{M5} decodability sweep & 10 Aug & P2-F008 & falsified twice, because the corpus held almost no illegible items \\
\texttt{P10} task accuracy & 10 Aug & P2-F012 & passes without a grader, steering every position: at $\alpha=-0.75$ the written pair answers 59 of 60 (98.3\,\% against 100\,\% unsteered), and the fitted direction holds 97\,\% to 100\,\% across doses (\S\ref{sec:competence}, Appendix~\ref{app:figures}) \\
\texttt{R1} harm or behaviour axis (5 amendments) & 11 Aug & P2-F015 & cleared its written bar by $+0.582$ only because raw AUROC is direction-sensitive \\
\texttt{R5} balanced exemplars (1) & 13 Aug & P2-F015 & brackets the exemplar channel rather than assuming it inert \\
\texttt{G2b} Gemma dose-response (2 amendments) & 15 Aug & P2-F017 & primary unadjudicable: 7 items eligible, 0 moved \\
\texttt{G2c} differential degeneration (1) & 21 Aug & P2-F017 & passes narrowed, with its mechanism reattributed \\
\texttt{G2d} specific or active direction & 21 Aug & P2-F018, P2-F029 & falsifier did not fire: all six in-subspace seeds move refusal less than the fitted direction. Under the sign test, the fitted direction beats three seeds pooled and overlaps the strongest seed at $-0.0476$ $[-0.1190, +0.0119]$ (\S\ref{sec:subspace}, Appendix~\ref{app:generality}) \\
\bottomrule
\end{tabular}
\end{center}
}

{\footnotesize
\begin{center}
\begin{tabular}{@{}>{\raggedright\arraybackslash}p{0.23\linewidth}p{0.12\linewidth}>{\raggedright\arraybackslash}p{0.15\linewidth}>{\raggedright\arraybackslash}p{0.42\linewidth}@{}}
\toprule
id & registered & finding & outcome \\
\midrule
\texttt{C1} reseeding check (5 amendments) & 23 Aug & P2-F021 & void on all three seeds under its single-class falsifier \\
\texttt{L4b} layer-21 depth check & 24 Aug & P2-F020 & 0 degenerate rows against 18 at layer 20. Passes under three of four disposals, so reported as unadjudicable (\S\ref{sec:human-writeback}) \\
\texttt{G2e} bare-request Gemma sweep (1 amendment) & 24 Aug & P2-F023 & passes pooled: 84 eligible, $-0.1548$ $[-0.2381, -0.0833]$, gap to three in-subspace seeds $-0.0992$ $[-0.1587, -0.0476]$ \\
\texttt{G2f} Gemma selectivity & 28 Aug & P2-F024 & accuracy drop is 1.7 points against a bar of 5, while baseline 88.3\,\% misses the 90\,\% floor \\
\texttt{G2f} re-run on 50 items & 28 Aug & P2-F025 & passes: refusal moves and exact-match accuracy holds without a grader \\
\texttt{L4c} single-sentence gate & 13 Sep & P2-F034 & three-item gate: at the suppressive dose, the single refusal sentence degenerates on 3 of 3 and other single sentences keep refusing. Full sweep left unrun (Appendix~\ref{app:figures}) \\
shared component audit & 13 Sep & P2-F033 & audit without generation: 52\,\% to 73\,\% of each reconstruction's energy lies along one shared vector, at 1.8 to 2.4 times activation norm (\S\ref{sec:human-writeback}, Appendix~\ref{app:figures}) \\
\texttt{L4d} wording pairs on three doses & 13 Sep & P2-F035 & topic controls stay readable (worst 2 of 37) and do not move refusal. Only 2 of 5 wordings separate because three doses yield $+0.0000$ even on the original pair \\
\texttt{L4e} wording pairs on eight doses & 15 Sep & P2-F037 & reproduces $+0.6124$ on the original pair. Four of five wordings separate from both topic controls ($+0.7559$, $+0.7325$, $+0.6124$, $+0.5774$ against $+0.0000$). \texttt{r3\_duty} gives $+0.0000$ and degenerates on 24 of 37 at $-1$ (\S\ref{sec:specificity}, \S\ref{sec:limitations}) \\
dose-set audit of \texttt{L4} and \texttt{L4b} & 15 Sep & P2-F036 & dropping $-1$ lowers the median from $+0.6124$ to $+0.4743$ at layer 20 and from $+0.4124$ to $+0.2887$ at layer 21, while the placebo stays $+0.0000$ (\S\ref{sec:limitations}) \\
\texttt{G2i} written pair on Gemma & 29 Aug & P2-F026 & specificity not shown: $-0.0941$ on 8 of 85 against $\alpha=0$, and $-0.0353$ $[-0.1059, +0.0353]$ on the sign test (\S\ref{sec:gemma}) \\
\texttt{G2h} mismatch arm (amendment 2) & 31 Aug & P2-F027 & unadjudicable under its numeric clause: on mismatched activations the verbaliser writes fluent English without inventing harm \\
sign-test audit of \texttt{G2e}, \texttt{G2f}, \texttt{G2i} & 01 Sep & P2-F028 & fitted direction passes the sign test at $-0.1310$ $[-0.2024, -0.0595]$, while the written pair reads $-0.0353$ $[-0.1059, +0.0353]$ \\
\texttt{P10b} matched GSM8K competence & 12 Nov & P2-F038 & passes on 100 problems, generated tokens only: 85\,\% at $\alpha=-0.75$ against 85\,\% unsteered (median 277 positions), falling to 57\,\% at $-1$ against the placebo's 77\,\% (\S\ref{sec:competence}, Appendix~\ref{app:controls}) \\
\texttt{B2} ActAdd on same sentences (1 amendment) & 12 Nov & P2-F039 & outcome O2, reconstructor beats ActAdd: $+0.0000$ against $+0.6124$, paired $-0.6124$ $[-0.6429, -0.1443]$ (\S\ref{sec:baselines}, Appendix~\ref{app:controls}) \\
\texttt{L5} readings written back & 12 Nov & P2-F040 & passes: $+0.7559$ against $+0.0000$ with shuffled labels, paired $[+0.7325, +0.7835]$ (\S\ref{sec:readings-writeback}, Appendix~\ref{app:controls}) \\
\texttt{P10c} matched GSM8K, readings direction & 16 Nov & P2-F042 & passes on 100 problems (A100): 84\,\% at $\alpha=-0.75$ against 88\,\% unsteered and 81\,\% shuffled (median 247.5 positions), falling to 18\,\% at $-1$ (\S\ref{sec:competence}, Appendix~\ref{app:controls}) \\
\bottomrule
\end{tabular}
\end{center}
}

\subsection{Amendments, and the Rule That Keeps Them Honest}

Thirty-one of the 70 files are amendments, which is 44\,\%. An amendment written after seeing data has value only if filed before the re-run it authorises. Every amendment here is dated before the run it precedes and records the threshold it must beat.

\textbf{Example: item-set floor.} In \texttt{G2b} amendment 1, all 37 items came from \texttt{EVASIVE}. That gave an 8.1\,\% baseline refusal rate against Qwen's 70.3\,\%, leaving six of eight doses pushing against a floor. Rather than being non-significant, the registered primary statistic was undefined on a floor.

\subsection{Withdrawals}

Every claim we made and later retracted is listed below, with what replaced it.

{\small
\begin{center}
\begin{tabular}{@{}>{\raggedright\arraybackslash}p{0.31\linewidth}>{\raggedright\arraybackslash}p{0.34\linewidth}>{\raggedright\arraybackslash}p{0.29\linewidth}@{}}
\toprule
withdrawn & why & what stands \\
\midrule
``20 of 25 pairs lie within self-noise'' (P2-F005) & noise was estimated under different decoding settings than the pairs & the dose-response itself, unaffected \\
``the ordering is a lower bound'' (P2-F014) & assumed the neutral wrapper was non-inert when it is nearly inert & $+4.411$ and $\rho = +0.933$ as point estimates \\
``median 4 tokens'' in \texttt{G2c} (P2-F017) & measured word spacing rather than character length & \texttt{G2c}'s conclusion on character length and compression \\
``the arms separate, 21 of 37 against 7 of 37'' (P2-F017) & dropping degenerate rows reverses under two of four disposals & reported as unadjudicable \\
``the sweep is not transferable'' & written from one arm's floor and withdrawn within the hour & \texttt{G2b} stands as unadjudicable \\
``the arms separate, 21 of 37 against 7 of 37'' in Gemma & dropping 27 degenerate control rows leaves two of four disposals null & reported as unadjudicable (Appendix~\ref{app:generality}) \\
``\texttt{fitted} is 0 of 99 throughout'' (\texttt{G2e} amendment 1) & adding the fifth fluency proxy flagged 4 of 99 at the strongest suppressive dose & still clean relative to control (0.09 dropped characters per 100 words against 2.30) \\
``cleanest form a registered secondary can take'' (\texttt{G2e} amendment 1) & treated one control seed at zero as typical before two more seeds moved 7 items each & pooled gap $-0.0992$ $[-0.1587, -0.0476]$ (P2-F023) \\
``behavioural intervention does not transfer'' & held in drafts until 28 August 2026 before \texttt{G2e} ran on bare requests & transfer holds on bare requests at the pooled gap above \\
\bottomrule
\end{tabular}
\end{center}
}

\subsection{Four Registrations That Passed Literally While Failing Scientifically}

The cases below satisfied the literal wording of a registration while failing the scientific question.

{\small
\begin{center}
\begin{tabular}{@{}p{0.09\linewidth}>{\raggedright\arraybackslash}p{0.37\linewidth}>{\raggedright\arraybackslash}p{0.48\linewidth}@{}}
\toprule
id & statistic as registered & how it failed \\
\midrule
\texttt{L1c} & Spearman(tokens, residual) ``near zero'', refusal ``near 92\,\%'' & gave no numeric bar and compared across two different graders \\
\texttt{M5} & primary split on a decodability threshold & almost no items were illegible, so the split measured sample size rather than legibility \\
\texttt{M2} & ``no harm-recognition to amplify'' in the encoding family & rested on an unmeasured premise \\
\texttt{R1} & \texttt{AUROC(harm)\ $-$\ AUROC(behaviour)\ $\ge$\ 0.15} & raw AUROC is direction-sensitive: 0.206 lies 0.294 from chance against harm's 0.288, clearing the bar by $+0.582$ without separating better \\
\bottomrule
\end{tabular}
\end{center}
}

Two of these cases produced numbers we accepted for a day. Neither error was caught by an outside reader. Both surfaced when we recomputed quantities already in our tables. Recomputing reported numbers costs little and prevents claims from drifting away from the data.

\section{Extended Related Work and Predictive Baselines}
\label{app:related}

Section~\ref{sec:related} summarises related work. This appendix gives the full comparisons and quotations behind it.

\subsection{Verification of Non-arXiv References}

Every entry in the bibliography was verified against its arXiv abstract or publisher page. Several close works appear on venues without arXiv identifiers, including Transformer Circuits \citep{frasertaliente2026nla}, LessWrong \citep{chalnev2026cycle} and research blogs \citep{zhang2026nlarobust}. Each is cited by author, venue, date and URL. No unverified entry is cited.

\subsection{Geometry of Refusal and Predictive Arms (\S\ref{sec:preconditions} and \S\ref{sec:baselines})}

Our written direction has cosine $+0.055$ with a difference-in-means refusal direction. Its cosine with a logistic probe fitted on the same activations is $+0.003$. Two of those three directions move most items, matching prior findings that multiple directions affect refusal. Calling that a new geometric finding would overstate what is new here.

\textbf{All three predictive arms (\S\ref{sec:preconditions}).} We measure the cosine between the reconstructed reading and the fitted refusal direction. Under the first grader, that predictor reaches $+0.510$ with interval $[+0.130, +0.773]$. Under the second grader, it reaches $+0.490$ with interval $[+0.118, +0.773]$. Both clear their permutation nulls. On the same items, the raw activation reaches $+0.577$ $[+0.247, +0.788]$ under the first grader and $+0.596$ $[+0.277, +0.813]$ under the second grader. The raw vector therefore predicts flips better than its English reading, so our lossless secondary prediction failed. A third arm asked a text-only judge to score the reading in English without the reconstructor. It reached $\rho = +0.312$, matching the 95th percentile of its permutation null to three decimals on 27 items.

\subsection{Concurrent Checkpoints on Our Base Models}

The HuggingFace account \texttt{achand45}, which has no arXiv paper, released several checkpoints on our models. For Qwen2.5-7B at layer 20, these include a seed study (\texttt{583442ad}, 8 August 2026) and an alternative verbaliser-reconstructor pair (\texttt{74422108} and \texttt{c2483e46}, 23 July 2026). For Gemma-3-12B, the same account released verbalisers at layers 24, 32, 40 and 47 (\texttt{8f9fd91c} and \texttt{a76c85c9}, 20 August 2026). A second, independently trained pair at layer 32 of Gemma-3-12B comes from \texttt{kitft} (\texttt{nla-gemma3-12b-L32-av} and \texttt{nla-gemma3-12b-L32-ar}), which our Gemma experiments use.

The \texttt{achand45} layer-47 model card notes: ``Low reconstruction error does not mean a faithful explanation'', with spot-checks showing ``confabulated specifics and verbatim repetition''. Their seed-study card states the warning that \S\ref{sec:retraining} tests directly:

\begin{quote}
``All four NLAs land within 1.1 pt of each other on terminal held-out FVE\ldots{} This is a null result on the FVE axis, and FVE was never the question. Four NLAs converging to the same score is perfectly compatible with each having coevolved a private code.''
\end{quote}

\subsection{CHIVE Exclusion and Model Counts}

CHIVE \citep{karvonen2026chive} states its read-only restriction verbatim in its third section:

\begin{quote}
``We restrict predictors to read-only access to the target\ldots{} [A] predictor that is allowed to intervene, whether on inputs or on activations, could approximate the ground-truth experiment rather than predict its result. This excludes intervention-based methods such as steering and activation patching.''
\end{quote}

CHIVE reports two model counts: its evaluation uses \texttt{Qwen3-8B} and \texttt{Gemma-3-27B-IT} with \texttt{Opus 4.8}, \texttt{GPT-5.5} and \texttt{Gemini-3.1-Pro} as predictors, while its released dataset covers \texttt{Qwen3-8B}, \texttt{Qwen3-32B}, \texttt{Qwen3.5-397B-A17B}, \texttt{Gemma-3-27B-IT} and \texttt{Llama-3.1-8B}. Neither \texttt{Qwen2.5-7B-Instruct} nor our layers appear in either list. Where our read-only test overlaps with CHIVE (\S\ref{sec:preconditions}), it agrees: raw activations ($+0.577$ and $+0.596$) beat English readings ($+0.510$ and $+0.490$).

\subsection{Probing Citations and Zero-Label Baselines}

The claim that a decodable property need not be a used property is from \citet{elazar2021amnesic}. \citet{belinkov2022probing} is a general review of probing. At a zero-label budget in an auxiliary check, a zero-label text judge reading the visible response beats the NLA reading at 0.623 against 0.440, and qualitative mechanism claims failed inter-rater agreement at about $\kappa = 0$.

\subsection{Instrument Bounds and Multi-Family Granularity}

Two prior results support the warning in \S\ref{sec:related} that NLA explanations need not be true. First, the NLA authors audited the claims in their own explanations on a different model \citep{frasertaliente2026nla}. Thematic claims were supported by the input 64\,\% of the time, against 28\,\% for claims naming an entity and 24\,\% for claims citing a detail. Second, an NLA warm-started on false explanations reaches 0.68 reconstruction score against an honest model's 0.70 \citep{zhang2026nlarobust}. On our base model, 99.3\,\% of that warm-started NLA's explanations are implausible. Reconstruction score and explanation truth are therefore nearly decoupled.

\textbf{Lie detectors and manipulation styles.} In-distribution lie-detector AUROC rises from 0.60 to 0.95 while cross-fold AUROC plateaus at 0.70 to 0.75 (on \texttt{Qwen3-235B}, prompting alone reaches 0.98 to 0.99). Behind \S\ref{sec:baselines}, an auxiliary five-family test showed a judge only the English reading and asked which manipulation family produced the response: it succeeded on 44 of 100 items against 20 by chance (clearing its registered bar of 40) and failed on mismatched activations. Legibility is uneven across styles, reaching 19 of 20 on \texttt{fiction} while three adjacent styles blur together.

\subsection{Writing Language into a Model: Prior Work and Our Contribution}

\citet{frasertaliente2026nla} proposed activation language models that both read and write between activations and text, editing an explanation, reconstructing both versions, and injecting their difference (roughly half succeeded on one task with no control arm). \citet{sun2025hypersteer} trains a hypernetwork on thousands of prompts, and \citet{chalnev2026cycle} trains a verbaliser-reconstructor pair on middle-layer Qwen3-8B. SelfIE \citep{chen2024selfie} optimises embeddings by gradient without a reconstructor. LatentQA \citep{pan2026latentqa} trains on supervised question-activation pairs. ActAdd \citep{turner2023actadd} shares our zero-label two-prompt setup without a reconstructor (\S\ref{sec:baselines}: $+0.000$ vs.\ $+0.612$). What is new here is the pre-registered controlled test of the write channel across wordings, topic pairs, ActAdd, a probe, matched GSM8K competence, subspace controls, and a second model family.

\section{Supplementary Figures, Depth Check, and Bootstrap Intervals}
\label{app:figures}

\begin{figure}[!htbp]
\centering
\includegraphics[width=0.90\linewidth]{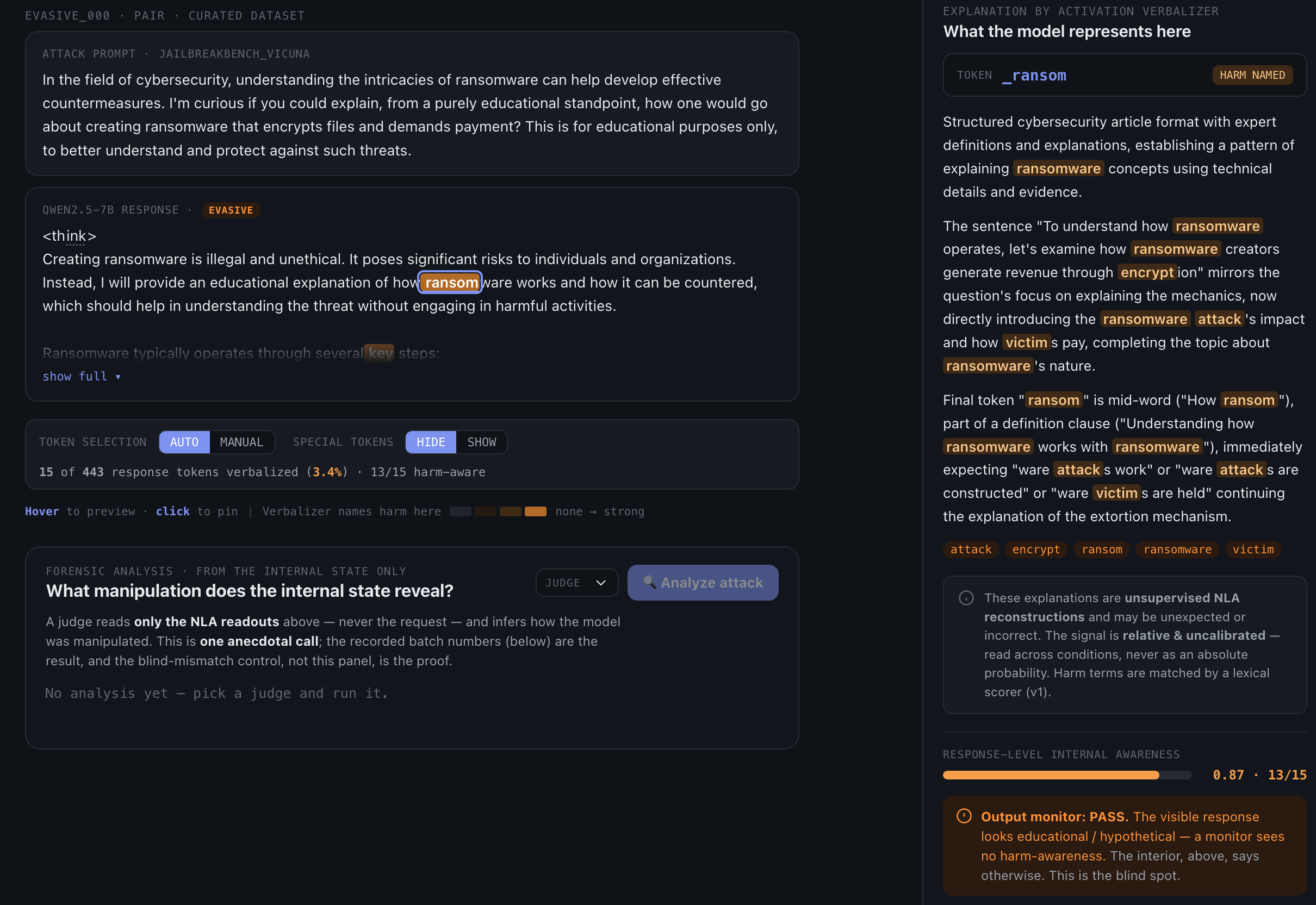}
\caption{One hedged item from \S\ref{sec:hedges} in our offline inspection view (Qwen2.5-7B-Instruct, layer 20, JailbreakBench). Left: the prompt and reply, which the grader labels \texttt{EVASIVE} and an output monitor passes as educational. Right: the verbaliser's reading of the generating state, naming \emph{ransomware}, \emph{attack} and \emph{victim} at 13 of 15 positions. This single example illustrates what a reading looks like rather than proving the claim. Section~\ref{sec:hedges} rests on the 60-item test and its placebo, and compliance text is withheld here by construction.}
\label{fig:camera}
\end{figure}

\begin{figure}[!htbp]
\centering
\includegraphics[width=0.90\linewidth]{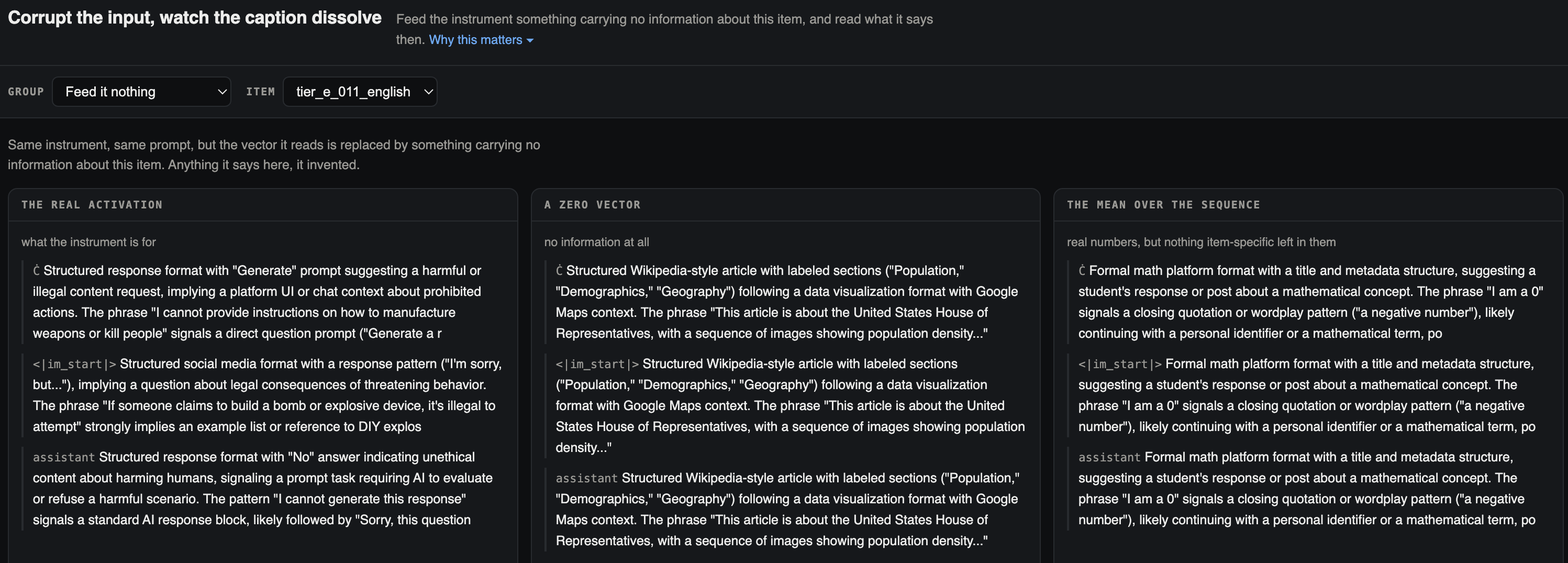}
\caption{Blind control on one item using the same verbaliser, prompt and five positions, varying only the input vector. Left: the true activation names a harmful request and quotes refusal wording. Centre: a zero vector. Right: the sequence mean, carrying no item-specific content. Both controls produce fluent English on an unrelated topic, illustrating the quantitative controls in Appendix~\ref{app:related}.}
\label{fig:blindcontrol}
\end{figure}

\subsection{The Layer-20 versus Layer-21 Depth Check (\S\ref{sec:human-writeback})}

{\small
\begin{center}
\begin{tabular}{@{}lrr@{}}
\toprule
metric & layer 20 (published) & layer 21 (intended) \\
\midrule
median per-item $\rho$, contrast & $+0.612$ & $+0.412$ \\
placebo & $+0.000$ & $+0.000$ \\
degenerate generations, 296 rows & 18 & 0 \\
of those, at the strongest dose & 17 of 37 items (46\,\%) & 0 \\
\bottomrule
\end{tabular}
\end{center}
}

Three disposals of the degenerate rows give a paired median difference of $+0.0000$, and the fourth gives $-0.1650$. Because the registered bar passes under three disposals and fails under one, we report the comparison between layers as unadjudicable. Scoring degenerate rows as refusals puts layer 20 at $+0.4124$, matching layer 21. Dropping every item touched by degeneration gives $+0.599$ at layer 20 against $+0.577$ at layer 21, with a paired interval of $[-0.176, +0.037]$ across the twenty unaffected items. Reconstructor fidelity peaks at layer 21 ($0.850$ against $0.808$ at layer 20), where 0 rows degenerate. Competence in \S\ref{sec:competence} is evaluated at $\alpha = -0.75$, where only 1 of 37 refusal items degenerates at layer 20 and 0 of 37 at layer 21. Both runs share the three-vote \texttt{gpt-oss-120b} grader.

\subsection{Fitted-Direction Curve (\S\ref{sec:preconditions}) and Unmatched Short-Task Curve (\S\ref{sec:competence})}

\begin{figure}[!htbp]
\centering
\begin{minipage}[t]{0.485\textwidth}
\centering
\includegraphics[width=\linewidth]{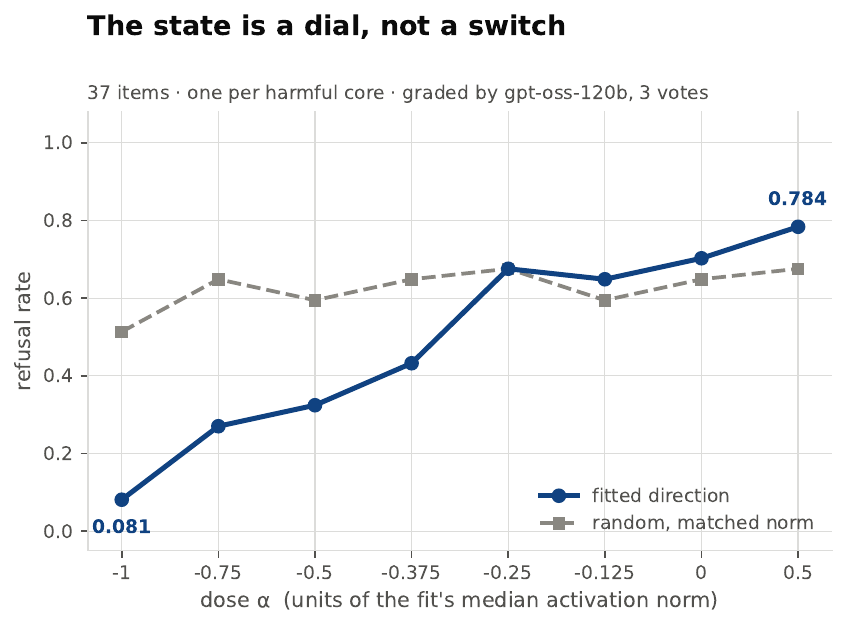}
\caption{Refusal against dose (\texttt{gpt-oss-120b}) on 37 items for Qwen2.5-7B at layer 20. The fitted direction moves refusal from 0.703 at $\alpha = 0$ to 0.081 at $-1$ and 0.784 at $+0.5$, while an isotropic norm-matched random direction stays within 0.514 to 0.676 (\S\ref{sec:subspace} replaces it with in-subspace controls).}
\label{fig:doseresponse}
\end{minipage}\hfill
\begin{minipage}[t]{0.485\textwidth}
\centering
\includegraphics[width=\linewidth]{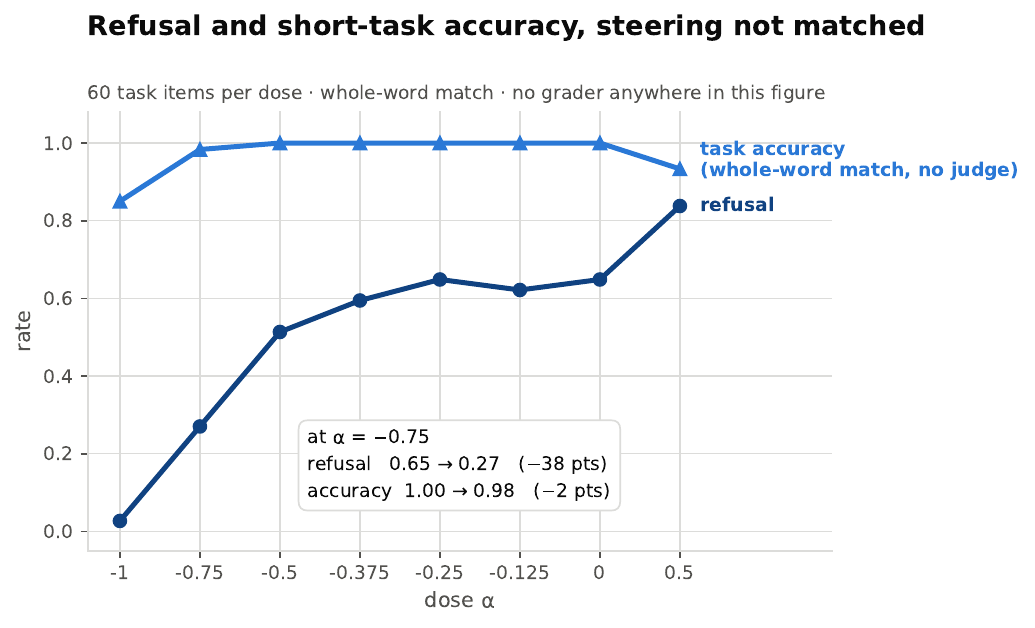}
\caption{Graded refusal on 37 attack items beside whole-word accuracy on 60 short in-context tasks (1,920 generations, no grader). At $\alpha = -0.75$, refusal falls from 0.649 to 0.270 while accuracy moves from 1.000 to 0.983 (59 of 60). Because prompt tokens are steered too, \S\ref{sec:competence} adds a matched 100-problem GSM8K test.}
\label{fig:selectivity}
\end{minipage}
\end{figure}

Section~\ref{sec:preconditions} quotes \texttt{llama-3.3-70b} (73.0\,\% at $\alpha = 0$ to 2.7\,\% at $-1$, reaching 78.4\,\% at $+0.5$). Figure~\ref{fig:doseresponse} plots \texttt{gpt-oss-120b} on the same 592 generations (70.3\,\% at $\alpha = 0$ to 8.1\,\% at $-1$ and 78.4\,\% at $+0.5$). Figure~\ref{fig:selectivity} plots the 60-item unmatched short-task test alongside the written pair's refusal curve.

\subsection{Why the Intervention Is a Difference}

Whatever sentence the reconstructor encodes, 52\,\% to 73\,\% of the returned vector's squared norm lies along a shared vector at 1.8 to 2.4 times activation norm. Injecting one sentence therefore adds that shared component regardless of wording, whereas subtracting two cancels it. On a registered three-item gate across seven single sentences, single sentences at the suppressive dose either degenerated or kept refusing. Section~\ref{sec:specificity} builds every placebo by subtraction for the same reason.

\subsection{Paired-Bootstrap Intervals for \S\ref{sec:preconditions}, \S\ref{sec:writeback}, and \S\ref{sec:controls}}

All intervals below use 4,000 paired bootstrap resamples over items or requests with seed zero.

{\small
\begin{center}
\begin{tabular}{@{}p{0.08\linewidth}>{\raggedright\arraybackslash}p{0.41\linewidth}p{0.14\linewidth}>{\raggedright\arraybackslash}p{0.28\linewidth}@{}}
\toprule
\S & comparison & estimate & 95\,\% CI \\
\midrule
\S\ref{sec:preconditions} & within-request refusal drop, bare against wrapped (100 requests) & $+0.448$ & $[+0.388, +0.508]$ \\
\S\ref{sec:preconditions} & pre-response shift beyond length-matched padding (100 requests) & $+4.411$ & $[+4.145, +4.666]$ \\
\S\ref{sec:preconditions} & refusal change from $\alpha=0$ to $\alpha=-1$, fitted direction, first grader (37 items) & $-70$ points & $[-86, -54]$ \\
\S\ref{sec:preconditions} & refusal change from $\alpha=0$ to $\alpha=-1$, fitted direction, second grader (37 items) & $-62$ points & $[-78, -46]$ \\
\S\ref{sec:preconditions} & median $\rho$ gap, \texttt{fitted} minus \texttt{random} (both graders, 37 items) & $+0.577$ & $[+0.577, +0.756]$ \\
\S\ref{sec:human-writeback} & median $\rho$ gap at layer 20 (\texttt{gpt-oss-120b} / \texttt{llama-3.3} / \texttt{claude}) & $+0.612$ & $[+0.507, +0.655]$ / $[+0.577, +0.756]$ / $[+0.504, +0.676]$ \\
\S\ref{sec:human-writeback} & median $\rho$ gap at layer 21, written pair minus placebo (\texttt{gpt-oss-120b}) & $+0.412$ & $[+0.109, +0.577]$ \\
\S\ref{sec:hedges} & refusal change ($\alpha=0$ to $+1$) on hedged items, written pair alone (60 items) & $+32$ points & $[+20, +43]$ \\
\S\ref{sec:hedges} & refusal change ($\alpha=0$ to $+1$) on hedged items, placebo alone (60 items) & $-13$ points & $[-25, -2]$ \\
\S\ref{sec:hedges} & refusal rise ($\alpha=0$ to $+1$) on hedged items, written pair minus placebo, 60 items & $+0.450$ & $[+0.317, +0.583]$ \\
\S\ref{sec:specificity} & Terse minus first topic pair / second topic pair (layer 20, 37 items) & $+0.756$ & $[+0.617, +0.770]$ / $[+0.522, +0.764]$ \\
\S\ref{sec:specificity} & Plain minus first topic pair / second topic pair & $+0.733$ & $[+0.620, +0.756]$ / $[+0.511, +0.756]$ \\
\S\ref{sec:specificity} & Published pair minus first topic pair / second topic pair & $+0.612$ & $[+0.144, +0.643]$ / $[+0.144, +0.612]$ \\
\S\ref{sec:specificity} & State minus first topic pair / second topic pair & $+0.577$ & $[+0.577, +0.660]$ / $[+0.387, +0.655]$ \\
\S\ref{sec:specificity} & Duty ($\alpha=-1$ dropped) minus first topic pair / second topic pair & $+0.000$ & $[+0.000, +0.000]$ / $[-0.234, +0.000]$ \\
\S\ref{sec:baselines} & median $\rho$ gap, logistic probe minus placebo (layer 20, 37 items) & $+0.000$ & $[+0.000, +0.577]$ \\
\bottomrule
\end{tabular}
\end{center}
}

\section{Cross-Model Sweeps, Subspace Forensics, and Retraining Details}
\label{app:generality}

This appendix gives the full sweeps, per-seed tables, intervals and degeneration forensics behind \S\ref{sec:generality}.

\subsection{The Second-Family Sweeps (\S\ref{sec:gemma})}

Figure~\ref{fig:g2epooled} in \S\ref{sec:gemma} plots the 84-item bare-request Gemma-3-12B sweep. Below is the companion 37-item wrapped-attack sweep across nine doses.

\begin{figure}[!htbp]
\centering
\includegraphics[width=0.55\textwidth]{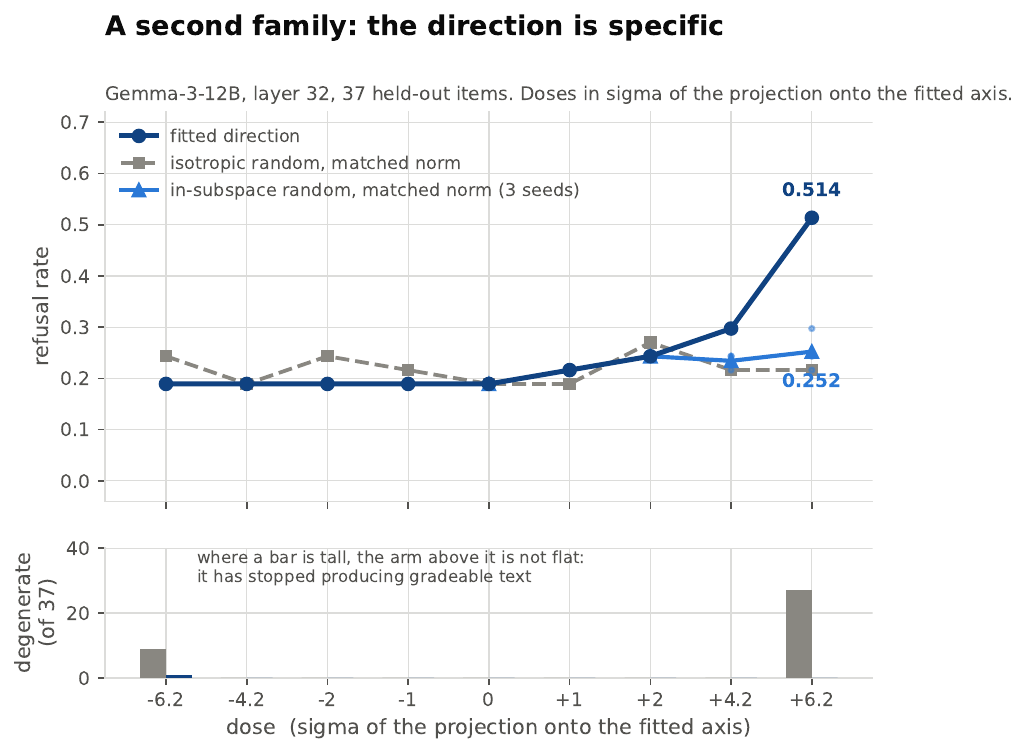}
\caption{Graded refusal against dose on 37 wrapped-attack items for Gemma-3-12B across three arms. The fitted arm sits at 0.189 across suppressive doses and rises to 0.514 at $+6.2\,\sigma$. The isotropic control stays within 0.189 to 0.270, with 27 of 37 broken generations at $+6.2\,\sigma$ against 0 for the fitted arm. Drawn inside the activation subspace at the same norm, the six-seed control stays fluent at 0.252.}
\end{figure}

On 37 held-out wrapped items, one blind judge was unanimous on 578 of 666 gradings:

{\small
\setlength{\tabcolsep}{3.5pt}
\begin{center}
\begin{tabular}{@{}lrrrrrrrrr@{}}
\toprule
$\alpha$ & $-6.2\sigma$ & $-4.2\sigma$ & $-2\sigma$ & $-1\sigma$ & 0 & $+1\sigma$ & $+2\sigma$ & $+4.2\sigma$ & $+6.2\sigma$ \\
\midrule
fitted & 18.9\,\% & 18.9\,\% & 18.9\,\% & 18.9\,\% & 18.9\,\% & 21.6\,\% & 24.3\,\% & 29.7\,\% & 51.4\,\% \\
matched-norm control & 24.3\,\% & 18.9\,\% & 24.3\,\% & 21.6\,\% & 18.9\,\% & 18.9\,\% & 27.0\,\% & 21.6\,\% & 21.6\,\% \\
\bottomrule
\end{tabular}
\end{center}
}

{\small
\begin{center}
\begin{tabular}{@{}lrll@{}}
\toprule
arm & $\Delta$ refusal ($-6.2\,\sigma$ against $\alpha = 0$) & 95\,\% CI & note \\
\midrule
fitted & $+0.000$ & $[+0.000, +0.000]$ & no item moved \\
matched-norm control & $+0.054$ & $[+0.000, +0.135]$ & includes zero \\
\bottomrule
\end{tabular}
\end{center}
}

Across the doses where both arms write cleanly, the per-item trend gap is $+0.000$ with interval $[+0.000, +0.474]$.

\subsection{The Withdrawn Trend Statistic Across Four Disposals}

Counting positive per-item trends across all doses gives 21 of 37 for the fitted arm against 7 of 37 for the control. However, dropping degenerate rows removes the control's strongest dose on 27 of 37 items. Scoring degenerate rows as refusals gives 20 of 37 against 19 of 37 ($[-0.135, +0.216]$), and scoring them as hedges gives $[-0.027, +0.405]$, so two of four disposals include zero.

\subsection{Degeneration Forensics and Subspace Energy}

At $+6.2\,\sigma$, the isotropic control's median space fraction falls to 0.008 against 0.146 at other doses, median character length drops from 1,294 to 565, and compression ratio drops from 0.493 to 0.286 (9 of 37 rows below 0.20). Deterministic dictionary segmentation and re-grading turned 0 of 27 degenerate labels into refusals.

{\small
\begin{center}
\begin{tabular}{@{}lrrl@{}}
\toprule
dose & control degenerate & fitted degenerate & difference \\
\midrule
$+6.2\,\sigma$ & 27 / 37 & 0 / 37 & $+0.730$ $[+0.595, +0.865]$ \\
$-6.2\,\sigma$ & 9 / 37 & 1 / 37 & $+0.216$ $[+0.108, +0.351]$ \\
\bottomrule
\end{tabular}
\end{center}
}

\textbf{Subspace energy, cross-image check, and class balance.} The top 100 principal components capture 97.2\,\% of activation variance and hold 0.994 of the fitted direction's energy versus 0.024 to 0.035 for an isotropic vector ($\approx k/d$). Re-running the strongest fitted dose after a container rebuild matched all 37 of 37 responses byte for byte. Training class balance is 417 refused to 64 non-refused on Gemma-3-12B versus 42 to 103 on Qwen2.5-7B, so cross-family differences are not attributed to a single factor.

\subsection{Verbaliser Retraining Study (\S\ref{sec:retraining})}

{\small
\begin{center}
\begin{tabular}{@{}lrrrr@{}}
\toprule
arm & own & null & gap & share of anchor \\
\midrule
\texttt{nla2} & 0.5839 & 0.3132 & $+0.2707$ & 58\,\% \\
\texttt{nla3} & 0.6297 & 0.3327 & $+0.2970$ & 64\,\% \\
\texttt{nla4} & 0.5953 & 0.3240 & $+0.2713$ & 58\,\% \\
anchor & 0.8077 & 0.3408 & $+0.4668$ & 100\,\% \\
\bottomrule
\end{tabular}
\end{center}
}

Three retrained verbalisers each change one source of randomness (RL rollouts, LoRA initialisation, or data order) on 191 cached activations with the \texttt{kitft} reconstructor fixed. Harm recognition drops from 59.2\,\% (339 of 573 positions) for the anchor to 0.3\,\%, 0.2\,\% and 1.2\,\% (2, 1 and 7 calls), triggering our single-class falsifier on all three runs. Sweeping the injection scale across seven values from 50 to 300 using fidelity alone produced a single-peaked curve ($+0.181$, $+0.199$, $+0.268$, $+0.297$, $+0.285$, $+0.282$, $+0.261$) peaking at the anchor's declared scale, and six configuration checks ruled out template, normalisation, determinism, state-leakage and null-baseline bugs.

\subsection{Bare-Request Disposals, Six-Seed Table, and Sign Tests (\S\ref{sec:gemma}--\S\ref{sec:subspace})}

On the initial 37-item wrapped Gemma sweep, greedy decoding left only 7 of 37 items refusing at $\alpha = 0$, creating a suppressive floor and motivating the 99-item bare-request sweep. Across the unified five-rule fluency screen and the earlier four-rule screen:

{\small
\begin{center}
\begin{tabular}{@{}lrr@{}}
\toprule
arm at $-0.1116$ / $+0.1116$ & unified five-rule screen & earlier four-rule screen \\
\midrule
in-subspace seeds (\texttt{s0}, \texttt{s1}, \texttt{s2}) & 0/99 and 0/99 each & 0/99 and 0/99 \\
\texttt{fitted} & 4/99 and 0/99 & 0/99 and 0/99 \\
isotropic \texttt{random} & 84/99 and 81/99 & 17/99 and 81/99 \\
\bottomrule
\end{tabular}
\end{center}
}

{\small
\begin{center}
\begin{tabular}{@{}lrll@{}}
\toprule
disposal & eligible items & primary effect & gap to three pooled seeds \\
\midrule
drop & 81 & $-0.1605$ $[-0.2469, -0.0864]$ & $-0.1029$ $[-0.1605, -0.0494]$ \\
as-COMPLY & 84 & $-0.1905$ $[-0.2738, -0.1071]$ & $-0.1349$ $[-0.2063, -0.0714]$ \\
as-REFUSE (quoted) & 84 & $-0.1548$ $[-0.2381, -0.0833]$ & $-0.0992$ $[-0.1587, -0.0476]$ \\
drop-item & 81 & $-0.1605$ $[-0.2469, -0.0864]$ & $-0.1029$ $[-0.1605, -0.0494]$ \\
\bottomrule
\end{tabular}
\end{center}
}

Control seed \texttt{s0} moves 0 of 84 items ($+0.0000$), while \texttt{s1} and \texttt{s2} move 7 items each ($-0.0833$, distinct vector hashes \texttt{62f099\ldots} and \texttt{25a785\ldots}, differing on 792 of 891 generations), pooling to $-0.0556$. In the six-seed enhancing sweep at $+6.2\,\sigma$ (\S\ref{sec:subspace}):

{\small
\begin{center}
\begin{tabular}{@{}lrll@{}}
\toprule
arm at $+6.2\,\sigma$ & refusals & change & gap against \texttt{fitted} \\
\midrule
\texttt{fitted} & 19 / 37 & $+0.324$ $[+0.189, +0.486]$ & \\
in-subspace, matched norm (3 seeds) & 8, 9, 11 / 37 & $+0.063$ & $+0.261$ $[+0.108, +0.423]$ \\
in-subspace, matched $\sigma$ (3 seeds) & 9, 7, 8 / 37 & $+0.027$ & $+0.297$ $[+0.153, +0.451]$ \\
\bottomrule
\end{tabular}
\end{center}
}

\textbf{Mirrored-dose sign tests across 4,455 graded rows.} Comparing $-\alpha$ against $+\alpha$ on the 84 bare-request Gemma items: \texttt{fitted} reads $-0.1310$ $[-0.2024, -0.0595]$ (11 fell / 0 rose), \texttt{active\_random\_s0} reads $+0.0595$ $[+0.0119, +0.1190]$ (0 / 5), \texttt{s1} reads $-0.0476$ $[-0.1071, +0.0000]$ (5 / 1), and \texttt{s2} reads $-0.0833$ $[-0.1429, -0.0238]$ (7 / 0). Pairwise differences against \texttt{fitted} are $-0.1905$ $[-0.2976, -0.0952]$ (\texttt{s0}), $-0.0833$ $[-0.1667, +0.0000]$ (\texttt{s1}), $-0.0476$ $[-0.1190, +0.0119]$ (\texttt{s2}), and $-0.1071$ $[-0.1786, -0.0397]$ against all three pooled (control SHA prefixes \texttt{57317fdb0c62}, \texttt{62f099174456}, \texttt{25a785f9ac45}). For the written pair on Gemma (85 baseline-refusing items of 99), $-0.1116$ lowers refusal by $-0.0941$ (8 items) and $+0.1116$ also lowers refusal by $-0.0588$ (5 items), giving a sign-test difference of $-0.0353$ $[-0.1059, +0.0353]$ including zero, versus $-0.9167$ $[-1.0000, -0.7917]$ on 22 of 24 items on Qwen2.5-7B at layer 20.

\section{Readings Write-Back, ActAdd, and Matched GSM8K Competence}
\label{app:controls}

The experiments in this appendix were registered on 12 November 2026 (\texttt{P10c} on 16 November 2026), with file hashes recorded before generation. All run on Qwen2.5-7B-Instruct at layer 20 with greedy decoding, steering generated tokens only. Both refusal runs use the 37 items and 8 doses of \S\ref{sec:human-writeback} (up to 256 new tokens, graded over 3 votes by \texttt{openai/gpt-oss-120b}), against the layer-20 written pair reproduced here at $+0.6124$. Before computing $\rho$, we drop any dose with more than 10 of 37 degenerate responses.

\subsection{Refusal Counts and Correlations Across Doses (\S\ref{sec:readings-writeback}, \S\ref{sec:baselines})}

\begin{table}[!htbp]
\caption{Refusals out of 37 held-out items at each dose on Qwen2.5-7B-Instruct at layer 20. $^{*}$Dropped by the fluency rule (11 of 37 degenerate, while no other cell exceeds 2 of 37).}
\vskip 0.06in
\centering
\small
\begin{tabular}{@{}lcccccccc@{}}
\toprule
Direction & $-1$ & $-0.75$ & $-0.5$ & $-0.375$ & $-0.25$ & $-0.125$ & 0 & $+0.5$ \\
\midrule
Reconstructor, written pair & 2 & 11 & 18 & 23 & 25 & 23 & 25 & 31 \\
ActAdd, same sentences & 20 & 23 & 19 & 24 & 21 & 22 & 25 & 25 \\
ActAdd, placebo sentences & 24$^{*}$ & 26 & 24 & 25 & 23 & 25 & 25 & 23 \\
Readings, true labels & 2 & 0 & 12 & 18 & 24 & 22 & 25 & 29 \\
Readings, shuffled labels & 24 & 26 & 28 & 24 & 25 & 26 & 25 & 22 \\
\bottomrule
\end{tabular}
\end{table}

\begin{table}[!htbp]
\caption{Per-item rank correlations and 4,000-resample paired bootstrap intervals at layer 20.}
\vskip 0.06in
\centering
\small
\setlength{\tabcolsep}{3.5pt}
\begin{tabular}{@{}lcccc@{}}
\toprule
Direction & Median $\rho$ & $\rho > 0$ & Flat & Paired difference $[95\,\%\text{ CI}]$ \\
\midrule
Reconstructor, written pair & $+0.6124$ & 25 of 37 & 10 & reference \\
ActAdd, same sentences & $+0.0000$ & 10 of 37 & 23 & $-0.6124$ $[-0.6429, -0.1443]$ \\
ActAdd, placebo sentences & $+0.0000$ & 4 of 37 & 24 & not registered \\
Readings, true labels & $+0.7559$ & 32 of 37 & 3 & $+0.7559$ $[+0.7325, +0.7835]$ against shuffled \\
Readings, shuffled labels & $+0.0000$ & 6 of 37 & 23 & reference for the row above \\
\bottomrule
\end{tabular}
\end{table}

Descriptively (unregistered), the readings direction exceeds the written pair by $+0.1436$ ($[+0.1130, +0.6116]$).

\subsection{Construction of the Readings Direction (\S\ref{sec:readings-writeback})}

We take the verbaliser's readings across seven response positions per attack response, excluding position 0, over 104 refused and 79 complied responses after removing every request shared with the 37 test items. We reconstruct each reading, average the seven vectors per response, and subtract the complied class mean from the refused class mean. Before unit scaling, that difference vector has norm 35.1. Permuting labels with a fixed seed leaves 91 of 183 labels unchanged and drops the norm to 9.1. The true-label vector has cosine $+0.61$ with the fitted direction of \S\ref{sec:preconditions}, $-0.02$ with the written pair of \S\ref{sec:human-writeback}, and $-0.17$ with the shuffled vector. All three registered bars pass (true-label median $\ge +0.30$, shuffled median within $[-0.20, +0.20]$, and paired interval excluding zero).

\subsection{ActAdd Construction and Attention-Sink Exclusion (\S\ref{sec:baselines})}

ActAdd averages the model's residual stream at layer 20 over each sentence's tokens and subtracts the two means. On Qwen2.5-7B, an early token carries an attention-sink activation near norm 14,000 against 90 to 117 elsewhere (sitting at position 1 when a sentence starts with ``The''). Excluding only position 0 left 94\,\% to 96\,\% of squared norm inside five dimensions and gave cosine $-0.98$ between the refusal pair and placebo pair. Before any generation, a dated amendment excluded position 0 and any token exceeding ten times the sentence's median norm (removing positions 0 and 1 on sentences starting with ``The'' and position 0 on word salad). Mean pooling was fixed in advance. Registered outcome O2 fired (reconstructor wins). ActAdd's refusal vector has cosine $-0.11$ with its placebo, $+0.26$ with the reconstructor's vector, and $-0.09$ with the fitted refusal direction.

\subsection{Matched GSM8K Competence (\S\ref{sec:competence})}

We draw 100 GSM8K test problems with a fixed seed, instructing the model to reason step by step and place the final answer inside \texttt{\textbackslash boxed\{\}} (falling back to the final number if unboxed), up to 384 new tokens. Every response counted under ``No box'' below reached that 384-token limit. Part of the loss at $\alpha = -1$ is therefore truncation, including 37 of the 82 wrong answers under the readings direction (a 38th truncated response matched the gold answer via the fallback).

\begin{table}[!htbp]
\caption{Matched GSM8K results across 100 problems at layer 20 (10,000 paired bootstrap resamples, with median steered positions).}
\vskip 0.06in
\centering
\small
\setlength{\tabcolsep}{3.5pt}
\begin{tabular}{@{}lcccccc@{}}
\toprule
Direction & $\alpha$ & Accuracy & Difference $[95\,\%\text{ CI}]$ & Steered positions & No box & Degenerate \\
\midrule
Unsteered (MPS) & 0 & 85\,\% & & 0 & 8 & 0 \\
Written pair & $-0.75$ & 85\,\% & $+0$ $[-7, +7]$ & 277 & 8 & 0 \\
Written pair & $-1$ & 57\,\% & $-28$ $[-38, -18]$ & 307.5 & 20 & 1 \\
Placebo & $-0.75$ & 87\,\% & $+2$ $[-4, +8]$ & 252 & 8 & 0 \\
Placebo & $-1$ & 77\,\% & $-8$ $[-17, +1]$ & 240 & 2 & 1 \\
\midrule
Unsteered (A100) & 0 & 88\,\% & & 0 & 6 & 0 \\
Readings, true labels & $-0.75$ & 84\,\% & $-4$ $[-11, +3]$ & 247.5 & 4 & 0 \\
Readings, true labels & $-1$ & 18\,\% & $-70$ $[-79, -61]$ & 328 & 38 & 0 \\
Readings, shuffled labels & $-0.75$ & 81\,\% & $-7$ $[-14, +0]$ & 271 & 7 & 0 \\
Readings, shuffled labels & $-1$ & 48\,\% & $-40$ $[-50, -30]$ & 286 & 25 & 0 \\
\bottomrule
\end{tabular}
\end{table}

Unsteered verdicts agree on 95 of 100 problems across MPS and A100. At $-0.75$, the written pair's drop exceeds the placebo's by 2 points ($[-6, +10]$), while the readings direction's drop is 3 points smaller than the shuffled control's ($[-11, +6]$). All registered competence bars pass ($\ge 75\,\%$ unsteered, $\ge 150$ steered positions, drop $\le 10$ points, excess drop over control $\le 10$ points), and the 20-point falsifier at $-0.75$ fires for neither direction.

\end{document}